\documentclass[10pt,twocolumn,letterpaper]{article}

\usepackage[pagenumbers]{cvpr} 

\usepackage{xspace}
\newcommand{\pmsd}[1]{{\scriptsize$\pm$#1}}  

\usepackage{multirow}
\usepackage{colortbl}  
\usepackage{fontawesome5}

\definecolor{cvprblue}{rgb}{0.21,0.49,0.74}

\definecolor{mygreen}{HTML}{008000}
\definecolor{myred}{HTML}{C00000}
\newcommand{\chworse}[1]{\textsubscript{\textcolor{myred}{#1}}}
\newcommand{\chbetter}[1]{\textsubscript{\textcolor{mygreen}{#1}}}
\newcommand{\chsame}[1]{\textsubscript{\textcolor{gray}{#1}}}

\usepackage[pagebackref,breaklinks,colorlinks,allcolors=cvprblue]{hyperref}

\def\confName{CVPR}
\def\confYear{2027}

\title{Glance to Update, One Pass to Decide: Real-Time Vision-Language-Action Models for Autonomous Driving  }

\author{
Arash Akbari\textsuperscript{1,2}\thanks{Work done during an internship at Honda Research Institute USA.}\quad
Nirav Savaliya\textsuperscript{1}\quad
Vikrant Nagpure\textsuperscript{3}\quad
Haruya Ishikawa\textsuperscript{3}\\
Yuki Kizumi\textsuperscript{3}\quad
Yanzhi Wang\textsuperscript{2}\quad
Nakul Agarwal\textsuperscript{1}\\[0.4em]
{\normalsize\textsuperscript{1}Honda Research Institute USA\quad
\textsuperscript{2}Northeastern University\quad
\textsuperscript{3}Honda Motor Co., Ltd.}\\[0.5em]
{\normalsize\faGlobe~\href{https://glancedrive.github.io}{https://glancedrive.github.io}}
}

\begin{document}
\maketitle
\begin{abstract}
Vision-language-action (VLA) models are emerging as a promising paradigm for autonomous driving, but their latency poses substantial challenges for real-time deployment. Two operations account for much of this cost: processing multi-camera visual histories and generating reasoning token by token. To overcome these limitations, we propose \textbf{GlanceDrive}, an acceleration framework for driving VLAs with three parts. First, Glance uses a small encoder to summarize changes since the last Look as compact delta tokens, which the VLA reads through gated attention alongside the Look’s cached context. Second, a Gaze Policy dynamically selects Look (read all camera frames), Glance (read compact visual updates), or Hold (follow the current plan). Third, One-Pass Decide scores candidate decision phrases in a single forward pass and plans from the selected phrase’s cached representation. We also introduce a real-time AlpaSim protocol that advances the vehicle on its previous plan during measured inference delays, revealing consequences hidden by standard evaluation that pauses for predictions. Across PhysicalAI-AV and nuReasoning, open-loop speedups in average computation per timestep reach 9.3–10.1× for Alpamayo 1.5, 2.0–2.2× for FlashDrive and 6.1–8.6× for Qwen-Drive-1.0, respectively, with comparable or lower minADE and improved nuReasoning planning scores. On standard (offline) closed-loop AlpaSim, GlanceDrive maintains comparable driving quality at 4.5× lower simulation-step latency; real-time evaluation preserves its standard-evaluation driving quality as slower baselines deteriorate.
\end{abstract}
    
\section{Introduction}
\label{sec:intro}

\begin{figure}[t]
  \centering
  \includegraphics[width=\columnwidth]{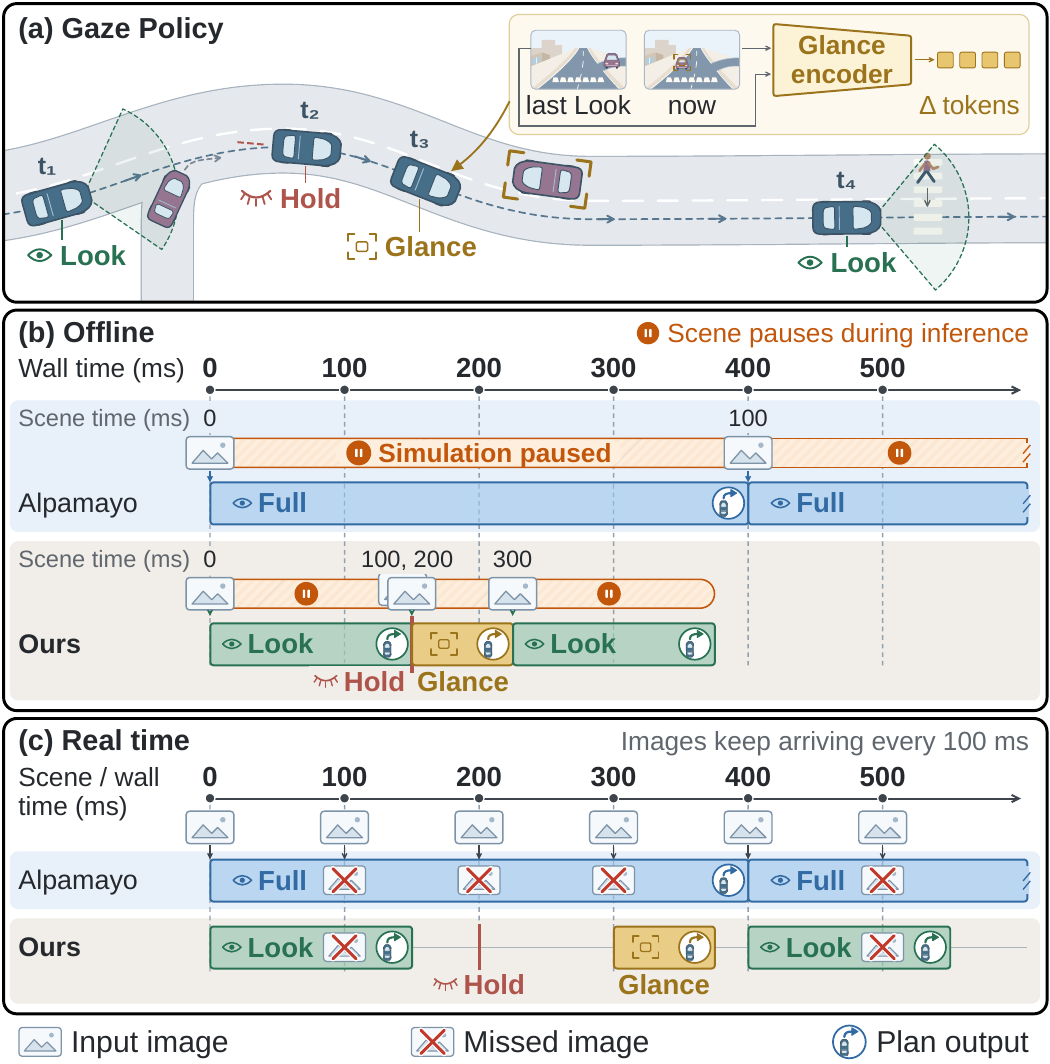}
  \caption{\textbf{Offline evaluation hides latency.} The Gaze Policy selects full scene processing (Look), compact updates (Glance), or plan reuse (Hold). (b) Offline evaluation pauses the simulator during inference. (c) In real time, Alpamayo 1.5 reuses plans during inference and misses frames; GlanceDrive updates more often.
  }
  \label{fig:motivation}
\end{figure}

VLA models are emerging as a promising approach to end-to-end autonomous driving~\cite{alpamyo-r1,simlingo,autovla,qwendrive}.
Their strong visual understanding helps them interpret complex and long-tail scenes, and their reasoning lets them state a driving decision before they predict a trajectory~\cite{alpamyo-r1,autovla}.
The same two abilities, however, make them computationally expensive, which challenges their deployment in real time.
While the model reads its observations and writes its reasoning, the vehicle advances, surrounding traffic moves, and new hazards can emerge. Hence, a plan that fits the scene when the computation begins may be outdated once it is ready.
This creates a fundamental challenge for driving VLAs: the computation used to make a better decision also delays the vehicle's response to a changing scene.

This computational cost has two main causes.
First, at every timestep, a driving VLA reads the images of several cameras, each with its recent history frames, as thousands of image tokens: in Alpamayo~1.5~\cite{alpamyo-r1}, four cameras with four frames each make up 2{,}880 of the 3{,}086 input tokens.
Second, a VLA that reasons writes its reasoning one token at a time, and the plan can only start once the reasoning is finished.
Together, they make one inference of Alpamayo~1.5 take 701\,ms on an RTX PRO 6000 GPU, while new camera frames arrive every 100\,ms, so the model needs several observation intervals to produce a single plan.

The time at which a plan becomes available is therefore central to evaluating a driving VLA.
In action forecasting,~\cite{girase2023latency} compares forecasts that are available at the same time, so that slower models must rely on older observations, and in closed-loop driving the delay also changes the state of the car and the observations it plans from (\cref{fig:motivation}).
Prior work accelerates driving VLAs along three lines.
FlashDrive~\cite{flashdrive}, token pruning~\cite{cao2026fastdrivevla} and quantization~\cite{akbari2026actquant, wang2025bitvla} make each inference cheaper, AutoVLA and BLUE~\cite{autovla,blue} decide when to reason, and Flex~\cite{yang2025flex} compresses all camera frames into a few learned scene tokens, at the cost of retraining the model for thousands of GPU hours.
All of them still run the model on every new frame at a fixed rate, although the scene changes little from one frame to the next, and write their reasoning token by token whenever they reason.
They are also evaluated open loop or in simulators that wait for every plan, which hides the cost of their delay.

\begin{figure*}[t]
  \centering
   \includegraphics[width=\textwidth]{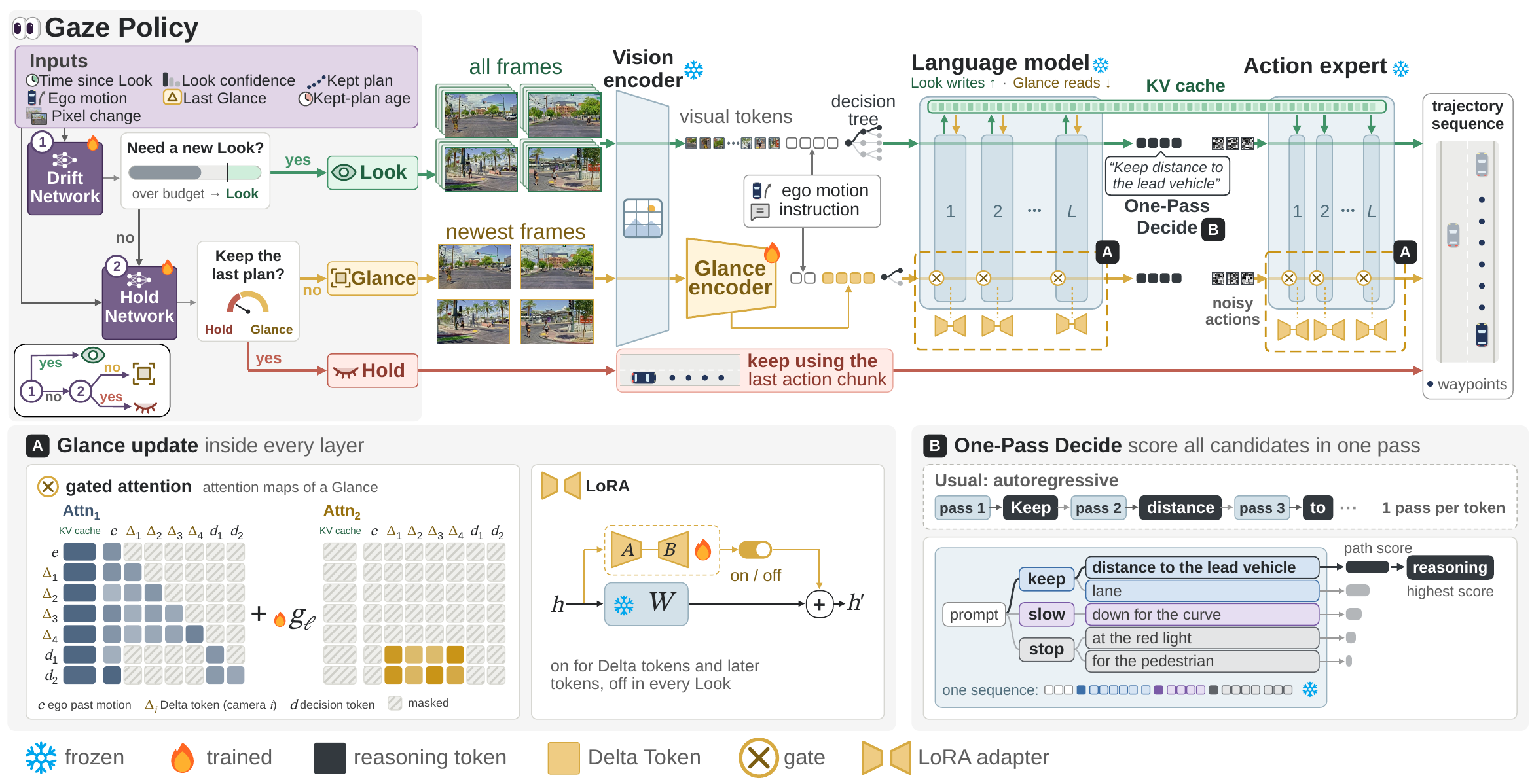}
  \caption{\textbf{Overview of GlanceDrive.}
  Top: before every timestep, the two small networks of the Gaze Policy choose a Look (encode all frames and decide with One-Pass Decide), a Glance (encode only the newest frames into a few delta tokens) or a Hold (keep using the last action chunk).
  Bottom left: in a Glance update, every layer attends to the delta tokens through a learned gate, next to the KV cache of the last Look, with LoRA adapters switched on.
  Bottom right: One-Pass Decide scores all candidate decisions in one forward pass instead of decoding the reasoning token by token.}
  \label{fig:overview}
\end{figure*}

To address these challenges, we propose GlanceDrive, an acceleration framework for driving VLAs that consists of three parts (\cref{fig:overview}).
First, Glance updates let the model read only what has changed.
A \emph{Look} reads all camera frames, as the original model does.
Between Looks, a small Glance encoder turns the new frames into a few delta tokens per camera, and a \emph{Glance} passes these tokens to the language backbone instead of thousands of image tokens.
The backbone reads them through gated attention next to the cached memory of the last Look.
Second, the \emph{Gaze Policy} decides before every timestep whether to Look, to Glance, or to \emph{Hold}.
A Hold does not run the model at all: the car follows the next waypoints of the trajectory that the model last predicted.
The policy predicts how far the plans of the Glances drift from those of a fresh Look and takes the next Look once the summed drift exceeds a budget.
Third, \emph{One-Pass Decide} replaces the written reasoning: it scores a fixed vocabulary of decision phrases in a single forward pass and hands the KV cache of the best decision to the action expert.
Together, the three parts set how much the VLA reads, when it reads, and how it reaches the decision that it plans from.

We evaluate the same acceleration framework on two distinct driving VLA families, Alpamayo~1.5~\cite{alpamyo-r1} and Qwen-Drive-1.0~\cite{qwendrive}.
Our evaluation measures planning quality and computational efficiency on PhysicalAI-AV~\cite{physicalai_av} and the long-tail scenarios of nuReasoning~\cite{nureasoning}, as well as in closed-loop driving with AlpaSim~\cite{alpasim}.
To measure the consequences of delayed decisions, our AlpaSim protocol charges each inference its measured time while the vehicle continues following its previous plan (\cref{fig:motivation}(c)).
We pair this protocol with the offline evaluation, in which the simulator waits for every plan, to distinguish changes in planning quality from the consequences of delayed updates.
This evaluation connects efficiency across models and datasets to its operational consequence: the quality of driving when computation takes time.
In summary, our contributions are:
\begin{itemize}
    \item \textbf{Self-distilled visual updates:}
    compact delta tokens and gated attention that incorporate new
    observations into the cached context of a frozen driving VLA.

    \item \textbf{Drift-aware scheduling:}
    a Gaze Policy that selects Look, Glance, or Hold and uses
    accumulated predicted drift to schedule full visual refreshes.

    \item \textbf{One-Pass Decide:}
    parallel scoring of decision phrases and reuse of the selected
    candidate's KV cache to condition trajectory prediction without
    sequential rationale generation.

    \item \textbf{Cross-family, latency-aware evaluation:}
    validation on two VLA families and two recorded datasets,
    together with paired offline and real-time AlpaSim
    protocols that connect computational efficiency to closed-loop
    driving outcomes.
\end{itemize}

\section{Related Work}
\label{sec:related}

\paragraph{Driving VLAs.}

Driving VLAs~\cite{autovla, fu2025orion, li2026drivevla, zhou2026spanvla, chi2026impromptu, wang2026unifying, zheng2026drivema} bring the world knowledge of pretrained vision-language models into end-to-end driving. Early models use language as an interface or auxiliary signal: DriveLM~\cite{sima2024drivelm} reasons through questions about perception, prediction and planning, SimLingo~\cite{simlingo} aligns language with actions, and ORION~\cite{fu2025orion} lets the language model emit a planning token for a generative planner. Recent models write a short reasoning before they act. AutoVLA~\cite{autovla} predicts discrete action tokens and learns when to reason, while Alpamayo-R1, Alpamayo 1.5~\cite{alpamyo-r1,alpamayo15_card} and Qwen-Drive-1.0~\cite{qwendrive} write a reasoning and then plan with a flow-matching action expert that reads the KV cache of the backbone. This design is expensive for two reasons: the model reads thousands of visual tokens at every timestep, and it writes its reasoning token by token before it can plan.

\paragraph{Efficient driving VLAs.}
Most efficient driving VLAs make each inference cheaper: token pruning keeps only part of the visual tokens~\cite{cao2026fastdrivevla,xiong2026prune2drive,sha2026stprune}, early exits and layer routing skip parts of the backbone~\cite{hu2025deead,hu2025naveE,yang2026scene}, and quantization lowers the precision of the weights~\cite{akbari2026actquant,wang2025bitvla}.
These methods are orthogonal to GlanceDrive, which decides how often the model has to look.
Flex~\cite{yang2025flex} encodes all cameras and frames into a few learned scene tokens but retrains the driving model for thousands of GPU hours.
FlashDrive~\cite{flashdrive} reuses the visual tokens of earlier frames and drafts the reasoning with a small model, Think at 5\,Hz~\cite{fastslowdriving} runs the backbone at a lower fixed rate, and DynVLA~\cite{shang2026dynvla} replaces the reasoning with a few tokens that forecast the scene.
GlanceDrive instead reads only what has changed, decides when to read everything again, and scores the decision in one pass, without a draft model or training.
BLUE~\cite{blue} learns when to skip the reasoning; it is orthogonal to GlanceDrive, and at the timesteps where BLUE reasons, One-Pass Decide can produce the decision.

\section{Method}
\label{sec:method}

We propose GlanceDrive, an acceleration framework for driving VLAs with three parts (\cref{fig:overview}).
A Glance update lets the model read a few delta tokens that describe what has changed in the scene, instead of all camera images (\cref{sec:glance}).
The Gaze Policy decides before every timestep whether to read all images, to read only what has changed, or to keep following the last trajectory (\cref{sec:gaze}).
One-Pass Decide scores all possible driving decisions in a single forward pass instead of writing the reasoning token by token (\cref{sec:opd}).
We use these parts in two versions: GlanceDrive-static reads all images at a fixed rhythm and only what has changed in between, and GlanceDrive-dynamic lets the Gaze Policy choose; both decide with One-Pass Decide.

\subsection{Problem Formulation}
\label{sec:formulation}

A driving VLA reads at every timestep $t$ a prompt $x_t$ with the last $F$ frames of each of $C$ cameras, the egomotion history $m_t$, which holds the past positions, headings and speeds of the car, and a driving instruction.
A frozen vision encoder maps the frame of camera $c$ at timestep $t$ to visual tokens $V^c_t$, and the language backbone turns the prompt into a key-value cache $\mathcal{M}_t$.
A VLA that reasons then writes a short reasoning token by token, and the reasoning joins the KV cache.
An action expert $u_\theta$ reads $\mathcal{M}_t$ and denoises by flow matching~\cite{lipman2023flow} the actions $z$ of the car for the next $H$ timesteps.
At each flow step $s$, it predicts the flow velocity $\mathbf{u}_s=u_\theta(z_s,s\mid\mathcal{M}_t)$, the direction in which the noisy actions $z_s$ move.
The denoised actions give the trajectory $\hat{Y}_t$ of $H$ waypoints, the positions that the car should reach at the next $H$ timesteps.

\subsection{Glance update}
\label{sec:glance}

From one timestep to the next, the scene changes only a little, but the VLA reads all of its visual tokens again.
GlanceDrive therefore reads the prompt in two ways.
A \textbf{Look} at timestep $t_0$ reads the whole prompt as the original model does and keeps its KV cache $\mathcal{M}_{t_0}$.
A \textbf{Glance} at a later timestep $t$, at the age $k=t-t_0$ of the Look, replaces the visual tokens with $N_\Delta$ \emph{delta tokens} per camera, $\Delta_t=\big[\Delta^1_t;\dots;\Delta^C_t\big]$, which describe how the scene has changed since the Look.
The backbone reads them with the current egomotion history $m_t$ and instruction next to the unchanged $\mathcal{M}_{t_0}$.
Since every Glance starts from the KV cache of the last Look, never from an earlier Glance, its errors do not add up over time.

\paragraph{Glance encoder.}
A small transformer, the Glance encoder, computes the delta tokens.
For camera $c$, it reads the visual tokens $\mathcal{Z}^c_t=\big[V^c_{t-F+1};\dots;V^c_t;V^c_{t_0}\big]$ of the current frames and of the newest frame of the Look, with learned embeddings of their camera and frame and a positional encoding.
Its $N_\Delta$ learned queries per camera carry embeddings of their camera and of the egomotion since the Look, taken from $m_{t_0}$ and $m_t$: the pose at $t_0$ relative to that at $t$, the speeds at both timesteps and the age $k$.
Each block applies self-attention over the queries of all cameras, cross-attention from the queries of each camera to its own tokens $\mathcal{Z}^c_t$, and an MLP.
A linear layer maps the output queries into the input space of the backbone.

\paragraph{Gated attention.}
If the delta tokens simply joined the attention, every query would split its attention between the KV cache and the new tokens, and the KV cache would lose weight even when nothing has changed.
We therefore keep the two apart: the delta tokens attend to the KV cache like any other token, but every token after them, including the queries of the action expert, reads them through a separate attention.
In each layer $\ell$, a learned gate $g_\ell$ adds this second attention to the first:
\begin{equation}
  o = \operatorname{Attn}\!\big(q, \mathbf{K}^{\ell}, \mathbf{V}^{\ell}\big)
    + g_\ell \, \operatorname{Attn}\!\big(q, \mathbf{K}^{\ell}_{\Delta}, \mathbf{V}^{\ell}_{\Delta}\big),
  \label{eq:gate}
\end{equation}
where $(\mathbf{K}^{\ell},\mathbf{V}^{\ell})$ are the keys and values of the KV cache of the Look and of the egomotion and instruction tokens of the current timestep, and $(\mathbf{K}^{\ell}_{\Delta},\mathbf{V}^{\ell}_{\Delta})$ are those of the delta tokens.
The first term is exactly what the query $q$ would read without the new frames, and the gate sets how much of the change each layer adds (\cref{sec:supp_gate} of the supplementary compares it with one shared attention in closed loop).

\paragraph{Self-distillation.}
A Glance should decide and plan as a fresh Look at the same timestep would.
This target needs no human trajectory, so the VLA can teach itself~\cite{hinton2015distilling}.
LoRA adapters~\cite{hu2022lora} let the frozen backbone and action expert read the delta tokens.
They act only in Glances, so a Look runs the original weights, and one copy of the weights serves both.
The Glance encoder, the gates and the adapters form the Glance model, whose parameters $\phi$ are the only ones we train.
For training, the frozen model first takes a Look at every timestep of windows of $W$ timesteps.
It stores its distribution $p^{\mathrm{L}}_t$ over the driving decisions and for each of its $J$ most likely decisions $v^{(i)}$, the noisy actions and the velocity of the action expert at every flow step.
Each training step then draws a Look at $t_0$, Glances at a few timesteps $t\ge t_0$, and one flow step $s_i$ for each decision.
The Glance predicts its own distribution $p^{\mathrm{G}}_t$ over the decisions and, from the same noisy actions $z_{s_i}$, the velocity $\mathbf{u}^{\mathrm{G}(i)}_{s_i}=u_{\theta,\phi}(z_{s_i},s_i\mid\mathcal{M}_{t_0},\Delta_t,v^{(i)})$, and learns to match both:
\begin{equation}
  \mathcal{L}_t(\phi) = \mathrm{KL}\big(p^{\mathrm{L}}_t \,\big\|\, p^{\mathrm{G}}_t\big)
  + \tfrac{\lambda}{J}\textstyle\sum_{i=1}^{J} \big\| \mathbf{u}^{\mathrm{G}(i)}_{s_i} - \mathbf{u}^{\mathrm{L}(i)}_{s_i} \big\|^2 ,
  \label{eq:distill}
\end{equation}
where $\mathbf{u}^{\mathrm{L}(i)}_{s_i}$ is the velocity of the fresh Look and $\lambda$ weighs planning against deciding.
Since $t_0$ is drawn at random, training covers every age from $0$ to $W{-}1$.

\paragraph{Static vs dynamic.}
The simplest way to use Glances is a fixed rhythm, which we call \textbf{GlanceDrive-static}.
It takes a Look every $n$ timesteps and a Glance at every timestep in between, and it never holds.
After a Look at $t_0$, the Glances at $t_0+1,\dots,t_0+n-1$ all read the KV cache of this Look, each with its own delta tokens, and the next Look comes at $t_0+n$.
A new Look can only start after the previous one has finished, so $n$ must be at least the number $k_{\min}$ of timesteps that one Look takes on the GPU.
\Cref{sec:gaze} replaces this fixed rhythm with a policy that adapts to the scene, which gives \textbf{GlanceDrive-dynamic}.

\subsection{Gaze Policy}
\label{sec:gaze}

How long a Glance stays accurate depends on the scene: at a red light, even an old trajectory stays valid for many timesteps, while in dense traffic the KV cache of a Look becomes outdated within a few, so a fixed schedule either wastes Looks or looks too rarely.
Moreover, every trajectory holds waypoints for the next $H$ timesteps, but the car only follows the first one, so at some timesteps the car can skip the model and follow the next waypoint of the trajectory from the previous model call.
We call this a \textbf{Hold} and the trajectory it follows the kept trajectory $\hat{Y}^{\mathrm{H}}_t$; no frame is lost, since the next Glance or Look reads the newest frames.
Before every timestep, the \textbf{Gaze Policy} chooses one of the three reading modes, $\pi_t\in\{\text{Look},\text{Glance},\text{Hold}\}$, with two small MLPs that run on the CPU.
The \emph{drift network} decides when a new Look is needed, and the \emph{hold network} decides whether the car can Hold or needs a Glance.
Both read a few features $\boldsymbol{\xi}_t$ that are known before the timestep runs, such as the ages of the Look and of the kept trajectory, the egomotion since the Look and how much each camera image has changed (refer to supplementary \cref{sec:supp_policy} for more details).

\paragraph{Drift network.}
The drift network works with a drift budget.
The policy adds up how far each Glance is expected to drift from what a fresh Look would plan, and takes a new Look once this sum exceeds the budget.
We measure the \emph{drift} of a Glance at timestep $t$ as $d_t=D\big(\hat{Y}^{\mathrm{G}}_t,\hat{Y}^{\mathrm{L}}_t\big)$, the mean distance $D(Y,Y')=\frac{1}{H}\sum_{j=1}^{H}\lVert y_j-y'_j\rVert$ between the waypoints of its trajectory and those of a fresh Look.
The drift network $f_\omega$ predicts this drift from $\boldsymbol{\xi}_t$.
Since the drift is heavy-tailed (see its histogram in \cref{sec:supp_policy} of the supplementary), the network predicts the logarithm of the drift, $\log(d_t+\epsilon)$, and is trained with the Huber loss, which keeps the rare very large drifts from dominating the training.
The small offset $\epsilon$ treats drifts of a few centimeters as zero.
While driving, the policy adds up the predicted drifts $\hat{d}_{t'}=\max\!\big(e^{f_\omega(\boldsymbol{\xi}_{t'})}-\epsilon,\,0\big)$ since the last Look at $t_0$,
\begin{equation}
  S_t=\textstyle\sum_{t'=t_0+1}^{t}\hat{d}_{t'} ,
  \label{eq:budget}
\end{equation}
and takes a new Look once $S_t$ exceeds the budget $B$, which happens sooner in a changing scene than in a calm one.

\paragraph{Hold network.}
The hold network $h_\psi$ predicts the probability $p_t$ that the kept trajectory $\hat{Y}^{\mathrm{H}}_t$ is worse than the trajectory $\hat{Y}^{\mathrm{G}}_t$ of a Glance by more than a margin $\mu$.
For training, both are compared with the human trajectory $Y^\ast_t$, which gives the label $y_t=\mathbf{1}\big[D(\hat{Y}^{\mathrm{H}}_t,Y^\ast_t)-D(\hat{Y}^{\mathrm{G}}_t,Y^\ast_t)>\mu\big]$, and the network is trained with the binary cross-entropy loss.
Together, the two networks give the reading mode
\begin{equation}
  \pi_t =
  \begin{cases}
    \text{Look} & \text{if } k \ge k_{\max} \text{ or } \big(k \ge k_{\min} \text{ and } S_t > B\big),\\
    \text{Hold} & \text{else if } p_t < \tau,\\
    \text{Glance} & \text{otherwise,}
  \end{cases}
  \label{eq:rule}
\end{equation}
where $k_{\max}=W$ is the oldest age of a KV cache that the Glance model saw in training.
The drift budget $B$ and the hold threshold $\tau$ are the two parameters of this rule, and they are what we set for GlanceDrive-dynamic: a larger budget gives fewer Looks, and a larger threshold gives more Holds.

\paragraph{Training the Gaze Policy.}
Both networks learn from \emph{paired windows}.
A paired window is a stretch of $W$ timesteps from a clip that the Glance model has not seen.
The VLA takes a Look at the first timestep of the window, and at every later timestep $t$ it runs both a Glance and a fresh Look.
Each pair gives the drift $d_t$, the target of the drift network.
The trajectory of every earlier timestep in the window can serve as the kept trajectory at $t$, and comparing it and the Glance with the human trajectory gives the labels $y_t$ of the hold network.

The same windows also set $B$ and $\tau$.
For any setting $(B,\tau)$, we replay the rule of \cref{eq:rule} on every window without running the VLA again: starting after the Look at the first timestep, the rule chooses a Glance or a Hold at each later timestep until it takes the next Look, and the stored trajectories give the trajectory that the car follows at each of these timesteps.
Each replay gives two averages over its timesteps: the cost $\Gamma(B,\tau)$, from the measured time of each reading mode on the target GPU, and the extra error $E(B,\tau)$, how much farther the trajectory that the car follows is from the human trajectory than that of a fresh Look.
GlanceDrive-dynamic uses the cheapest setting whose extra error is at most that of GlanceDrive-static, $E_{\mathrm{s}}$, plus a small tolerance $\eta$:
\begin{equation}
  (B^\star,\tau^\star)=\operatorname*{arg\,min}_{B,\,\tau}\; \Gamma(B,\tau)\quad\text{s.t.}\quad E(B,\tau)\le E_{\mathrm{s}}+\eta .
  \label{eq:select}
\end{equation}
Each window is replayed with networks trained without its clip, and both networks are then trained on all windows.

\begin{table*}[t]
  \centering
  \caption{\textbf{Offline closed-loop driving in AlpaSim} the simulator waits for every plan. Latency per simulation step on one H100.}
  \label{tab:alpasim_nodelay}
  \footnotesize
  \setlength{\tabcolsep}{4pt}
  \resizebox{\ifdim\width>\textwidth\textwidth\else\width\fi}{!}{%
  \begin{tabular}{lcccccccc}
    \toprule
    \multirow{2}{*}{Method} & \multicolumn{2}{c}{Collision$\downarrow$} & Off- & Plan & \multicolumn{2}{c}{AlpaSim score$\uparrow$} & Latency & \multirow{2}{*}{Speed-up$\uparrow$} \\
    \cmidrule(lr){2-3}\cmidrule(lr){6-7}
    & all & at fault & road$\downarrow$ & dev.$\downarrow$ & all & at fault & (ms)$\downarrow$ & \\
    \midrule
    Alpamayo~1.5~\cite{alpamyo-r1}       & 0.096             & 0.024             & 0.095             & 0.26             & 0.82             & 1.31             & 1{,}320\pmsd{95}         & 1.00$\times$ \\
    \quad + FlashDrive~\cite{flashdrive} & \textbf{0.080}    & 0.042             & \underline{0.083} & 0.20             & \textbf{1.02}    & 1.33             & 463\pmsd{34}             & 2.85$\times$ \\
    \quad + FlashDrive (16-bit)~\cite{flashdrive}          & \underline{0.095} & 0.054             & \textbf{0.073}    & 0.20             & \underline{1.00} & 1.33             & 458\pmsd{37}             & 2.88$\times$ \\
    \midrule
    \rowcolor{cvprblue!10}
    \quad + GlanceDrive-static           & 0.101             & \underline{0.020} & 0.092             & \underline{0.07} & 0.86             & \underline{1.49} & \underline{320}\pmsd{12} & \underline{4.12$\times$} \\
    \rowcolor{cvprblue!10}
    \quad + GlanceDrive-dynamic          & \underline{0.095} & \textbf{0.019}    & 0.091             & \textbf{0.05}    & 0.89             & \textbf{1.52}    & \textbf{294}\pmsd{30}    & \textbf{4.49$\times$} \\
    \midrule[\heavyrulewidth]
    Qwen-Drive-1.0~\cite{qwendrive}      & \textbf{0.400}    & 0.116             & 0.175             & \textbf{0.20}    & \textbf{0.13}    & 0.26             & 1{,}326\pmsd{44}         & 1.00$\times$ \\
    \midrule
    \rowcolor{cvprblue!10}
    \quad + GlanceDrive-static           & \underline{0.412} & \textbf{0.100}    & \textbf{0.152}    & 0.27             & \textbf{0.13}    & \textbf{0.30}    & \underline{365}\pmsd{14} & \underline{3.63$\times$} \\
    \rowcolor{cvprblue!10}
    \quad + GlanceDrive-dynamic          & 0.430             & \underline{0.107} & \underline{0.156} & \underline{0.25} & \textbf{0.13}    & \underline{0.29} & \textbf{340}\pmsd{34}    & \textbf{3.90$\times$} \\
    \bottomrule
  \end{tabular}}
\end{table*}

\subsection{One-Pass Decide}
\label{sec:opd}

Chain-of-causation reasoning~\cite{alpamyo-r1} anchors the reasoning of a driving VLA, such as ``Keep distance to the lead vehicle since it is slowing down'', to a driving decision from a fixed set.
We collect this set $\mathcal{D}$ of decision phrases, such as ``Keep lane'', from the model's own reasoning (more details are in \cref{sec:supp_opd} of the supplementary).
Since the set is fixed, the model does not need to write its reasoning token by token to decide.
\textbf{One-Pass Decide} instead scores all decisions in a single forward pass and plans from the best one.
It leaves out the justification that follows the decision, such as ``since it is slowing down'', which does not help the plan.

\paragraph{Scoring all decisions in one pass.}
We append all phrases of $\mathcal{D}$ to the prompt $x_t$ as one sequence, each followed by a period and the end-of-reasoning token with which the model closes its reasoning before the action expert plans.
Phrases that begin with the same words share the tokens of these words, so the sequence forms a prefix tree.
An attention mask lets each token attend only to the prompt and to the earlier tokens of its own phrase, as in tree verification for speculative decoding~\cite{miao2023specinfer}, and each token gets the position that it would have if its phrase directly followed the prompt.
The output at each token is thus exactly the model's next-token distribution over its token vocabulary, as if the model had written this phrase alone.
From these outputs, the score of a phrase $v=(w_1,\dots,w_{|v|})$ is the log-probability that the model writes $v$ and then ends the decision with one of the tokens $\mathcal{T}(v)$ that can follow it, such as ``since'' or a period:
\begin{equation}
  \begin{split}
  \rho(v) ={}& \textstyle\sum_{m=1}^{|v|} \log p_\theta(w_m \mid x_t, w_{<m}) \\
  &+ \log \textstyle\sum_{w \in \mathcal{T}(v)} p_\theta(w \mid x_t, v).
  \end{split}
  \label{eq:opd}
\end{equation}
Without the second term, a phrase would always score at least as high as every longer phrase that it begins.
The decision is $v_t^\star=\arg\max_{v\in\mathcal{D}} \rho(v)$, and since its end-of-reasoning token is already in the KV cache, the action expert plans right away, as if the model had written $v_t^\star$ as its whole reasoning.

\section{Experiments}
\label{sec:experiments}

\begin{table}[t]
  \centering
  \caption{\textbf{Open-loop planning on PhysicalAI-AV} with the released models. Latency per timestep on one H100.}
  \label{tab:paiav}
  \small
  \setlength{\tabcolsep}{4pt}
  \resizebox{\ifdim\width>\columnwidth\columnwidth\else\width\fi}{!}{%
  \begin{tabular}{lcccc}
    \toprule
    \multirow{2}{*}{Method} & minADE$_1$ & minADE$_6$ & Latency & \multirow{2}{*}{Speed-up$\uparrow$} \\
    & (m)$\downarrow$ & (m)$\downarrow$ & (ms)$\downarrow$ & \\
    \midrule
    Alpamayo~1.5~\cite{alpamyo-r1}       & 1.784\pmsd{0.209}             & \textbf{0.808}\pmsd{0.111}    & 1{,}284\pmsd{113}       & 1.00$\times$ \\
    \quad + FlashDrive~\cite{flashdrive} & 1.715\pmsd{0.206}             & 0.870\pmsd{0.111}             & 271\pmsd{54}            & 4.74$\times$ \\
    \quad + FlashDrive (16-bit)~\cite{flashdrive}          & 1.700\pmsd{0.196}             & 0.860\pmsd{0.107}             & 253\pmsd{39}            & 5.07$\times$ \\
    \midrule
    \rowcolor{cvprblue!10}
    \quad + GlanceDrive-static           & \textbf{1.452}\pmsd{0.214}    & \underline{0.836}\pmsd{0.115} & \underline{166}\pmsd{4} & \underline{7.74$\times$} \\
    \rowcolor{cvprblue!10}
    \quad + GlanceDrive-dynamic          & \underline{1.458}\pmsd{0.217} & 0.848\pmsd{0.111}             & \textbf{137}\pmsd{27}   & \textbf{9.34$\times$} \\
    \midrule[\heavyrulewidth]
    Qwen-Drive-1.0~\cite{qwendrive}      & \textbf{1.145}\pmsd{0.114}    & \textbf{1.054}\pmsd{0.109}    & 1{,}414\pmsd{84}        & 1.00$\times$ \\
    \midrule
    \rowcolor{cvprblue!10}
    \quad + GlanceDrive-static           & \underline{1.151}\pmsd{0.113} & \underline{1.072}\pmsd{0.110} & \underline{254}\pmsd{1} & \underline{5.58$\times$} \\
    \rowcolor{cvprblue!10}
    \quad + GlanceDrive-dynamic          & 1.160\pmsd{0.109}             & 1.080\pmsd{0.105}             & \textbf{233}\pmsd{45}   & \textbf{6.06$\times$} \\
    \bottomrule
  \end{tabular}}
\end{table}

\begin{table*}[t]
  \centering
  \caption{\textbf{Open-loop planning on nuReasoning} with the fine-tuned models. Latency per timestep on one H100.}
  \label{tab:nureasoning}
  \footnotesize
  \setlength{\tabcolsep}{4pt}
  \resizebox{\ifdim\width>\textwidth\textwidth\else\width\fi}{!}{%
  \begin{tabular}{l|ccccc|ccc|cc}
    \toprule
    \multirow{2}{*}{Method} & \multicolumn{8}{c|}{Planning performance} & \multicolumn{2}{c}{Efficiency} \\
    \cmidrule(lr){2-9}\cmidrule(l){10-11}
    & NC$\uparrow$ & DA$\uparrow$ & EP$\uparrow$ & CF$\uparrow$ & HL$\uparrow$ & NPS$\uparrow$ & ADE (m)$\downarrow$ & FDE (m)$\downarrow$ & Latency (ms)$\downarrow$ & Speed-up$\uparrow$ \\
    \midrule
    Alpamayo~1.5~\cite{alpamyo-r1}       & 90.39             & 93.62             & 91.89             & 99.73             & 65.30             & 68.55             & 1.50             & 4.15             & 1{,}615         & 1.00$\times$ \\
    \quad + FlashDrive~\cite{flashdrive} & 88.88             & \underline{93.67} & \textbf{92.22}    & \underline{99.87} & 63.18             & 66.52             & 1.53             & 4.30             & 350             & 4.62$\times$ \\
    \quad + FlashDrive (16-bit)~\cite{flashdrive}          & 88.53             & 93.63             & \underline{92.21} & 99.83             & 63.46             & 66.50             & 1.54             & 4.29             & 357             & 4.52$\times$ \\
    \midrule
    \rowcolor{cvprblue!10}
    \quad + GlanceDrive-static           & \underline{90.79} & \textbf{93.75}    & 91.68             & \textbf{99.98}    & \textbf{70.05}    & \textbf{70.72}    & \textbf{1.32}    & \textbf{3.68}    & \underline{193} & \underline{8.36$\times$} \\
    \rowcolor{cvprblue!10}
    \quad + GlanceDrive-dynamic          & \textbf{90.86}    & \textbf{93.75}    & 91.45             & \textbf{99.98}    & \underline{69.98} & \underline{70.68} & \underline{1.33} & \underline{3.71} & \textbf{160}    & \textbf{10.10$\times$} \\
    \midrule[\heavyrulewidth]
    Qwen-Drive-1.0~\cite{qwendrive}      & 85.60             & 91.70             & \textbf{94.11}    & \underline{99.50} & \textbf{63.83}    & 63.68             & \textbf{1.39}    & \textbf{4.22}    & 1{,}885         & 1.00$\times$ \\
    \midrule
    \rowcolor{cvprblue!10}
    \quad + GlanceDrive-static           & \textbf{85.75}    & \textbf{93.38}    & \underline{92.91} & \textbf{99.67}    & \underline{63.42} & \textbf{64.67}    & \underline{1.42} & \underline{4.37} & \underline{260} & \underline{7.26$\times$} \\
    \rowcolor{cvprblue!10}
    \quad + GlanceDrive-dynamic          & \underline{85.72} & \underline{93.33} & 92.83             & 99.48             & 63.17             & \underline{64.47} & 1.43             & 4.39             & \textbf{218}    & \textbf{8.63$\times$} \\
    \bottomrule
  \end{tabular}}
\end{table*}

\subsection{Setup}
\label{sec:setup}

\paragraph{Models and baselines.}
We apply GlanceDrive to Alpamayo~1.5-10B~\cite{alpamyo-r1} and to Qwen-Drive-1.0~\cite{qwendrive}, a recent state-of-the-art driving VLA that releases its models for PhysicalAI-AV and AlpaSim.
Both write a short reasoning before a flow-matching action expert plans the next 6.4 and 5\,s, respectively.
We use the released models, with the reinforcement-learning planner of Qwen-Drive-1.0, and on nuReasoning their versions fine-tuned on its training split.
We compare with the original models and, on Alpamayo~1.5, with FlashDrive~\cite{flashdrive}, run with its released code both as released and at the 16 bits of GlanceDrive.
FlashDrive does not carry over to Qwen-Drive-1.0: its streaming reuses the frames that the last timestep has read, but Qwen-Drive-1.0 reads frames 0.5\,s apart, so consecutive timesteps share no frame.

\paragraph{Benchmarks.}
In closed loop, we drive the 913 public scenes of AlpaSim~\cite{alpasim} offline, where the simulator waits for every plan as in FlashDrive, and again in real time (\cref{sec:realtime}).
In open loop, on PhysicalAI-AV~\cite{physicalai_av}, we follow FlashDrive and stream 100 validation clips at 10\,Hz for 12\,s, scoring every timestep.
Since the clips of one data chunk come from one country, we make three draws of 100 clips from disjoint chunks and report the mean and standard deviation over the draws.
nuReasoning~\cite{nureasoning} scores one plan per clip on its 1{,}000 long-tail validation clips (for more details refer to \cref{sec:supp_setup} of the supplementary).

\paragraph{Metrics.}
In AlpaSim, we report the fractions of drives with a collision, an at-fault collision and an off-road event, the plan deviation~\cite{flashdrive} and the AlpaSim scores, the distance driven per incident~\cite{alpamyo-r1}.
As in Alpamayo~\cite{alpamyo-r1}, we apply both scoring rules of AlpaSim: a drive is scored until its first collision or off-road event, and until the car is 4\,m from the human trajectory (both rules are detailed in \cref{sec:supp_closedloop}).
On PhysicalAI-AV, we report minADE$_1$, the average distance between the human trajectory and the plan that the car follows, and minADE$_6$, the same for the closest of six plans (how the six plans are drawn in \cref{sec:supp_metrics} of the supplementary).
On nuReasoning, we report the planning score NPS and its parts~\cite{nureasoning}.
Latency is the model time per timestep, or per simulation step in AlpaSim, and every speed-up is relative to the original model on the same GPU (how we time every method on each GPU is described in supplementary \cref{sec:supp_latency}).

\paragraph{Implementation.}
All learned parts of GlanceDrive use training splits only, and no setting is tuned on validation or test data.
The Glance model and the Gaze Policy learn from two disjoint groups of training clips with windows of $W=16$ timesteps, and the decision set holds 82 phrases for the released Alpamayo~1.5 and 56 for the fine-tuned one.
A Glance of Alpamayo~1.5 reads $N_\Delta=16$ delta tokens per camera, 64 in total, instead of its 2{,}880 visual tokens.
On the H100, one Look of Alpamayo~1.5 takes 343\,ms, or 3.4 timesteps (\cref{tab:ablation}).
We therefore set $n=k_{\min}=4$ (\cref{sec:supp_tradeoff} tests rarer Looks), and the Gaze Policy takes a Look at the latest $k_{\max}=16$ timesteps after the last one, with $\eta=1$\,cm.
Our engine runs the weights of the VLA unchanged with CUDA graphs and a static KV cache, encodes each camera frame once and uses the step caching of FlashDrive.
Its action expert starts from zero instead of random noise, which we call the noise-free planner.
\Cref{sec:supp_method} details the training of each part and our engine.

\subsection{Main Results}
\label{sec:results}

\begin{table}[t]
  \centering
  \caption{\textbf{Closed-loop driving in AlpaSim in real time}, released Alpamayo~1.5 on an RTX PRO 6000, all 913 public scenes. Subscripts: change from driving the same scenes offline on the same GPU; \textcolor{myred}{red}: worse in real time, \textcolor{mygreen}{green}: better.}
  \label{tab:alpasim_rt}
  \small
  \setlength{\tabcolsep}{3pt}
  \resizebox{\ifdim\width>\columnwidth\columnwidth\else\width\fi}{!}{%
  \begin{tabular}{lcccccc}
    \toprule
    \multirow{2}{*}{Method} & \multicolumn{2}{c}{Collision$\downarrow$} & Off- & Plan & \multicolumn{2}{c}{AlpaSim score$\uparrow$} \\
    \cmidrule(lr){2-3}\cmidrule(l){6-7}
    & all & at fault & road$\downarrow$ & dev.$\downarrow$ & all & at fault \\
    \midrule
    Alpamayo~1.5~\cite{alpamyo-r1}       & 0.188\chworse{+0.080} & 0.158\chworse{+0.131} & 0.350\chworse{+0.265} & 0.55\chworse{+0.29} & 0.17\chworse{$-$0.64} & 0.18\chworse{$-$1.22} \\
    \quad + FlashDrive~\cite{flashdrive} & 0.103\chworse{+0.004} & 0.066\chworse{+0.013} & 0.165\chworse{+0.085} & 0.39\chworse{+0.18} & 0.54\chworse{$-$0.40} & 0.63\chworse{$-$0.64} \\
    \quad + FlashDrive (16-bit)~\cite{flashdrive}          & 0.128\chworse{+0.035} & 0.100\chworse{+0.044} & 0.192\chworse{+0.115} & 0.42\chworse{+0.21} & 0.41\chworse{$-$0.58} & 0.45\chworse{$-$0.82} \\
    \midrule
    \rowcolor{cvprblue!10}
    \quad + GlanceDrive-static           & \underline{0.082}\chbetter{$-$0.021} & \underline{0.023}\chbetter{$-$0.001} & \textbf{0.078}\chbetter{$-$0.013} & \underline{0.06}\chsame{0.00} & \textbf{1.06}\chbetter{+0.20} & \textbf{1.68}\chbetter{+0.23} \\
    \rowcolor{cvprblue!10}
    \quad + GlanceDrive-dynamic          & \textbf{0.081}\chbetter{$-$0.013} & \textbf{0.021}\chworse{+0.003} & \underline{0.088}\chsame{0.000} & \textbf{0.05}\chsame{0.00} & \underline{1.00}\chbetter{+0.08} & \underline{1.55}\chworse{$-$0.04} \\
    \bottomrule
  \end{tabular}}
\end{table}

\paragraph{Closed loop.}
Offline in AlpaSim (\cref{tab:alpasim_nodelay}), both versions of GlanceDrive on Alpamayo~1.5 have less than half the at-fault collision rate of both versions of FlashDrive (0.020 and 0.019 against 0.042 and 0.054), and the original model has 0.024.
Their rates of any collision are close to those of the baselines, since most of their collisions are rear-end collisions by the replayed traffic, which does not react to the car.
FlashDrive (16-bit) leaves the road less often than GlanceDrive (0.073 against 0.092 and 0.091).
GlanceDrive drives 1.49 and 1.52\,km per at-fault incident, against 1.33\,km for FlashDrive and 1.31\,km for the original model, for which NVIDIA reports $1.37\pm0.10$~\cite{alpamayo15_card}.
Counting every incident, FlashDrive drives slightly farther (1.02 against 0.86 and 0.89\,km).
The plans of GlanceDrive change three to five times less from one timestep to the next, an effect of the noise-free planner.
A simulation step takes 294\,ms with GlanceDrive-dynamic, 4.5 times less than with the original model and 1.6 times less than with FlashDrive, since rendering, control and physics take the same time for every method.
On Qwen-Drive-1.0, a simulation step takes 3.6 and 3.9 times less time with GlanceDrive.
Both versions leave the road less often than the original model (0.152 and 0.156 against 0.175) and are at fault about as often (0.100 and 0.107 against 0.116).
GlanceDrive-dynamic collides more often (0.430 against 0.400), mostly in rear-end collisions.

\paragraph{Open loop.}
On PhysicalAI-AV (\cref{tab:paiav}), the plan that Alpamayo~1.5 follows is closer to the human with GlanceDrive than with every baseline: its minADE$_1$ is 1.452 and 1.458\,m, against 1.784\,m for the original model and 1.715 and 1.700\,m for FlashDrive.
Within every draw, both versions of GlanceDrive are 0.20 to 0.31\,m closer to the human than both versions of FlashDrive, and on NVIDIA's own test list of 644 clips they are 0.42\,m closer (more details are in supplementary \cref{sec:supp_openloop}).
With six plans, the original model stays slightly ahead (minADE$_6$ of 0.808 against 0.836 and 0.848\,m).
GlanceDrive-dynamic needs 137\,ms per timestep on the H100, 9.3 times less than the original model and 2.0 times less than FlashDrive.
On Qwen-Drive-1.0, both versions are within 1.5\,cm of the original model in minADE$_1$ and need 254 and 233\,ms per timestep, 5.6 and 6.1 times less.

\paragraph{Long-tail scenarios.}
On nuReasoning (\cref{tab:nureasoning}), GlanceDrive on Alpamayo~1.5 reaches an NPS of 70.72 and 70.68, against 68.55 for the original model and 66.52 for FlashDrive, with the largest gains in HL, ADE and FDE.
FlashDrive scores the same without its quantization (66.50).
Its lower score therefore does not come from the 4-bit weights.
GlanceDrive-dynamic is 10 times faster than the original model and 2.2 times faster than FlashDrive.
The original model and FlashDrive sample their plans, and their rows are means over six and three runs.
On Qwen-Drive-1.0, GlanceDrive reaches an NPS of 64.67 and 64.47 against 63.68, with 7.3 and 8.6 times less latency.

\begin{figure}[t]
  \centering
  \includegraphics[width=0.99\columnwidth]{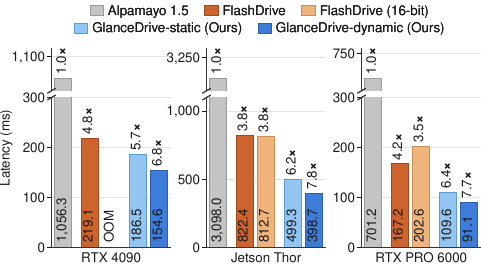}
  \caption{\textbf{Latency on edge and workstation GPUs} in ms per timestep; above each bar, the speed-up over Alpamayo~1.5 on the same GPU. OOM: out of memory.}
  \label{fig:devices}
\end{figure}

\subsection{Driving in Real Time}
\label{sec:realtime}

\Cref{tab:alpasim_rt} drives the AlpaSim scenes in real time, with every model on an RTX PRO 6000 workstation GPU: each plan reaches the car only after its inference has finished, and the car follows its previous plan until then.
The subscripts give the change from driving the same scenes offline on the same GPU.
The baselines need much longer per inference and plan on fewer frames , and their delay shows on the road: the off-road rate rises by 0.265 to 0.350 for the original model and by 0.085 and 0.115 for both versions of FlashDrive, while the rates of GlanceDrive barely change.
Both versions of GlanceDrive collide, collide at fault and leave the road less often than every baseline, and drive 1.68 and 1.55\,km per at-fault incident, against 0.18 to 0.63\,km for the baselines.

\subsection{Latency on Other GPUs}
\label{sec:devices}

\Cref{fig:devices} times every method on the RTX PRO 6000, an RTX 4090 and the embedded Jetson Thor, on the 100 clips of the first draw.
GlanceDrive-dynamic needs 91, 155 and 399\,ms per timestep, 7.7, 6.8 and 7.8 times less than the original model and 1.8, 1.4 and 2.1 times less than FlashDrive.
It keeps the 16-bit weights of the VLA and still fits on the 24\,GB RTX 4090, where FlashDrive without its quantization runs out of memory.

\subsection{Ablations}
\label{sec:ablation}

\begin{table}[t]
  \centering
  \caption{\textbf{GlanceDrive ablation} on PhysicalAI-AV, released Alpamayo~1.5. Each indented row adds one step to the row above it.}
  \label{tab:ablation}
  \small
  \setlength{\tabcolsep}{3pt}
  \resizebox{\ifdim\width>\columnwidth\columnwidth\else\width\fi}{!}{%
  \begin{tabular}{@{}lcccc@{}}
    \toprule
    \multirow{2}{*}{Method} & minADE$_1$ & minADE$_6$ & Latency & \multirow{2}{*}{Speed-up$\uparrow$} \\
    & (m)$\downarrow$ & (m)$\downarrow$ & (ms)$\downarrow$ & \\
    \midrule
    Alpamayo~1.5~\cite{alpamyo-r1}                                  & 1.784\pmsd{0.209} & 0.808\pmsd{0.111} & 1{,}284\pmsd{113} & 1.00$\times$ \\
    \quad + FlashDrive~\cite{flashdrive}                            & 1.715\pmsd{0.206} & 0.870\pmsd{0.111} & 271\pmsd{54}      & 4.74$\times$ \\
    \quad + FlashDrive (16-bit)~\cite{flashdrive}                                     & 1.700\pmsd{0.196} & 0.860\pmsd{0.107} & 253\pmsd{39}      & 5.07$\times$ \\
    \quad + Inference optimizations                                 & 1.767\pmsd{0.212} & 0.807\pmsd{0.108} & 590\pmsd{49}      & 2.18$\times$ \\
    \quad\quad + Step caching                                        & 1.621\pmsd{0.209} & 0.850\pmsd{0.117} & 539\pmsd{50}      & 2.38$\times$ \\
    \quad\quad\quad + Noise-free planner                             & 1.444\pmsd{0.206} & 0.850\pmsd{0.117} & 539\pmsd{50}      & 2.38$\times$ \\
    \quad\quad\quad\quad + One-Pass Decide                           & 1.405\pmsd{0.204} & 0.837\pmsd{0.110} & 343\pmsd{15}      & 3.74$\times$ \\
    \quad\quad\quad\quad\quad + Glance update (static)                & 1.452\pmsd{0.214} & 0.836\pmsd{0.115} & 166\pmsd{4}       & 7.74$\times$ \\
    \quad\quad\quad\quad\quad\quad + Gaze Policy (dynamic)           & 1.458\pmsd{0.217} & 0.848\pmsd{0.111} & 137\pmsd{27}      & 9.34$\times$ \\
    \bottomrule
  \end{tabular}}
\end{table}

\begin{table}[t]
  \centering
  \caption{\textbf{Gaze Policy ablation} on PhysicalAI-AV, released Alpamayo~1.5: the reading modes that the policy may choose, with One-Pass Decide and the noise-free planner. Bold: best; underlined: second best.}
  \label{tab:calls}
  \small
  \setlength{\tabcolsep}{4pt}
  \resizebox{\ifdim\width>\columnwidth\columnwidth\else\width\fi}{!}{%
  \begin{tabular}{ccc|cccc}
    \toprule
    \multirow{2}{*}{Look} & \multirow{2}{*}{Glance} & \multirow{2}{*}{Hold} & minADE$_1$ & minADE$_6$ & Latency & \multirow{2}{*}{Speed-up$\uparrow$} \\
    & & & (m)$\downarrow$ & (m)$\downarrow$ & (ms)$\downarrow$ & \\
    \midrule
    \checkmark &            &            & \textbf{1.405}\pmsd{0.204}    & \textbf{0.837}\pmsd{0.110}    & 343\pmsd{15}             & 3.74$\times$ \\
    \checkmark & \checkmark &            & \underline{1.458}\pmsd{0.211} & \underline{0.840}\pmsd{0.115} & 161\pmsd{10}             & 7.98$\times$ \\
    \checkmark &            & \checkmark & 1.514\pmsd{0.220}             & 0.901\pmsd{0.117}             & \textbf{101}\pmsd{7}     & \textbf{12.66$\times$} \\
    \rowcolor{cvprblue!10}
    \checkmark & \checkmark & \checkmark & \underline{1.458}\pmsd{0.217} & 0.848\pmsd{0.111}             & \underline{137}\pmsd{27} & \underline{9.34$\times$} \\
    \bottomrule
  \end{tabular}}
\end{table}

Both ablations use the three draws of \cref{tab:paiav}, where every timestep of a clip is scored.
They thus show how GlanceDrive behaves over consecutive timesteps.
Further ablations are provided in supplementary \Cref{sec:supp_ablations}.

\paragraph{GlanceDrive ablation.}
\Cref{tab:ablation} adds the parts of GlanceDrive one at a time and shows where its accuracy and speed come from.
Inference optimizations leave the accuracy of the model unchanged and cut its latency from 1{,}284 to 590\,ms per timestep.
Step caching, taken from FlashDrive, brings the plan that the car follows 15\,cm closer to the human at 539\,ms but adds 4\,cm to minADE$_6$, as FlashDrive also reports~\cite{flashdrive}, and the noise-free planner brings it another 18\,cm closer.
One-Pass Decide then cuts the latency to 343\,ms and improves minADE$_1$ and minADE$_6$ by 4 and 1\,cm.
Glance updates halve the latency again (GlanceDrive-static, 166\,ms) for 4.7\,cm of minADE$_1$, and the Gaze Policy saves another 29\,ms for 0.6\,cm.

\paragraph{Gaze Policy ablation.}
\Cref{tab:calls} restricts the Gaze Policy to the marked reading modes, each with its setting chosen on the training windows by the same rule.
Looks alone follow the human most closely but need 343\,ms per timestep, 2.5 times as long as the full method.
With Glances, the model stays within 1\,cm of the full method at 161\,ms, while Holds alone are the fastest (101\,ms) but 5.3 to 6.1\,cm less accurate than the settings with Glances.
With all three reading modes, the policy saves another 24\,ms per timestep at almost no cost in accuracy, and only the full method is among the two best in both minADE$_1$ and latency.

\section{Conclusion}

We present GlanceDrive, an acceleration framework for driving VLAs that combines adaptive visual processing with parallel decision scoring. Glance encodes scene changes as delta tokens, the Gaze Policy selects Look, Glance, or Hold, and One-Pass Decide scores candidate decision phrases in parallel. Open-loop evaluation on PhysicalAI-AV and nuReasoning shows comparable or improved planning quality, with speedups of 9.3–10.1× for Alpamayo 1.5, 6.1–8.6× for Qwen-Drive-1.0, and 2.0–2.2× over FlashDrive on Alpamayo. Paired offline and real-time AlpaSim evaluations show that GlanceDrive largely preserves its offline driving quality under measured inference delays, while slower baselines deteriorate. It also travels more than twice as far per at-fault incident as every tested baseline in real time.

\section*{LLM Usage Statement}
We used Claude (Anthropic) as a supporting tool in preparing this work. It was used to generate code, which the authors reviewed, edited, and verified. For all other aspects, including writing, related work, experiments, figures, data, and research ideas, its use was limited to editing or refining author-produced content. Wee did not share the manuscript with any LLM provider for reviewer-style feedback. The authors take full responsibility for the paper's content. 

{
    \small
    \bibliographystyle{ieeenat_fullname}
    \bibliography{main}
}

\clearpage
\setcounter{page}{1}
\maketitlesupplementary
\appendix

\crefformat{appendix}{Sec.~#2#1#3}
\Crefformat{appendix}{Section~#2#1#3}
\crefformat{subappendix}{Sec.~#2#1#3}
\Crefformat{subappendix}{Section~#2#1#3}
\crefformat{subsubappendix}{Sec.~#2#1#3}
\Crefformat{subsubappendix}{Section~#2#1#3}
\setcounter{table}{0}
\setcounter{figure}{0}
\renewcommand{\thetable}{S\arabic{table}}
\renewcommand{\thefigure}{S\arabic{figure}}
\renewcommand{\theHtable}{S\arabic{table}}
\renewcommand{\theHfigure}{S\arabic{figure}}

This supplementary material follows the order of the paper.
\Cref{sec:supp_method} completes the method: the Glance model, the two networks of the Gaze Policy and the choice of its setting, the decision set of One-Pass Decide, and the engine that runs GlanceDrive.
\Cref{sec:supp_setup} describes the data, the metrics, the closed-loop protocol and how we measure latency.
\Cref{sec:supp_results} gives further results on PhysicalAI-AV, in AlpaSim and for cross-device deployment, and qualitative examples, and \cref{sec:supp_ablations} further ablations of the gated attention, of the Look rhythm and the Gaze Policy settings, and of the justification in the reasoning.

\section{Method Details}
\label{sec:supp_method}

\subsection{Glance Model}
\label{sec:supp_glance}

\begin{table}[!t]
  \centering
  \caption{\textbf{Glance model} (PhysicalAI-AV; nuReasoning differs only where noted).}
  \label{tab:supp_glance}
  \footnotesize
  \setlength{\tabcolsep}{3pt}
  \begin{tabular}{@{}l>{\raggedright\arraybackslash}p{0.56\columnwidth}@{}}
    \toprule
    \multicolumn{2}{@{}l}{\emph{Glance encoder}} \\
    Inputs per camera & 4 current frames + newest frame of the Look, 180 vision tokens each (frozen vision encoder) \\
    Egomotion input & pose at the Look seen from now, speed now and at the Look, age $k$ (8 numbers) \\
    Queries & 16 per camera, 4 cameras: 64 delta tokens \\
    Blocks & 4 $\times$ (self-attention over all queries, cross-attention to the own camera, MLP) \\
    Width, heads, parameters & 1{,}024, 16, 77\,M \\
    Output & linear to 4{,}096 (zero init) + $4{\times}4$ pooled newest frame \\
    \midrule
    \multicolumn{2}{@{}l}{\emph{Reading the delta tokens}} \\
    Gates & one per layer (36 backbone + 36 expert), $g=\tanh(\alpha)$, $\alpha_0=0.5$ \\
    Adapters & LoRA rank 16, scale 32, all attention and MLP projections \\
    \midrule
    \multicolumn{2}{@{}l}{\emph{Training}} \\
    Windows & $W=16$; Look among the first 12 (nuReasoning: 15) \\
    Glances per window & up to 6, ages 0--15 \\
    Loss & \cref{eq:distill}, $\lambda=10$, one flow step per decision \\
    Decisions & 82 phrases (nuReasoning: 56) \\
    Optimizer & AdamW, $\beta=(0.9,0.95)$, no weight decay \\
    Learning rate & encoder $2{\times}10^{-4}$, LoRA $10^{-4}$, gates $5{\times}10^{-3}$ \\
    Schedule & 50 warm-up steps, cosine to 10\%, gradient clip 1.0 \\
    Steps & 1{,}000 (one epoch), 1 window per GPU, 4 GPUs \\
    \bottomrule
  \end{tabular}
\end{table}

\begin{table}[!t]
  \centering
  \caption{\textbf{Inputs of the two networks of the Gaze Policy.} The pixel change is the mean absolute difference of $40{\times}72$ grey thumbnails, taken as the logarithm of one plus that difference.}
  \label{tab:supp_inputs}
  \footnotesize
  \setlength{\tabcolsep}{3pt}
  \begin{tabular}{@{}lr>{\raggedright\arraybackslash}p{0.58\columnwidth}@{}}
    \toprule
    Group & \# & Inputs \\
    \midrule
    Age & 1 & timesteps $k$ since the Look \\
    Egomotion & 8 & as the Glance encoder's egomotion input \\
    Pixel change & 8 & newest frame of each camera vs.\ the Look's and vs.\ the previous one \\
    Look & 3 & top probability, margin to the second, entropy of its decision \\
    Last Glance & 11 & decision changed; its top probability and margin; KL to the Look; plan change at 1, 2, 3, 5\,s and heading at 3\,s; drift at 6.4 and 3\,s \\
    Kept trajectory & 6 & speed and heading change of the car; speed, speed change and largest sideways offset of the trajectory a Hold would keep; speed now \\
    Kept-trajectory age & 1 & $a=k-r$ \\
    \bottomrule
  \end{tabular}
\end{table}

\Cref{tab:supp_glance} lists the architecture of the Glance encoder and the training settings of the Glance model (\cref{sec:glance}).
The same model, trained once on windows of $W=16$ timesteps, serves GlanceDrive-static and GlanceDrive-dynamic.
For each training window, the frozen model first takes a Look with One-Pass Decide at every timestep and stores its distribution over the decision set and, for its most likely decisions, the noisy actions and the velocity of the action expert at the flow steps that the sampler evaluates; these are the targets of \cref{eq:distill}.
In each training step, the Look is drawn among the first timesteps of the window, and up to six timesteps at or after it that have targets are trained as Glances, so the trained ages cover $0$ to $W{-}1$.
Each gate of \cref{eq:gate} is $g_\ell=\tanh(\alpha_\ell)$, and we start it half open ($\alpha_\ell=0.5$).
A gate that starts closed ($\alpha_\ell=0$) passes no gradient to the encoder, whose random output in turn gives the gate no useful signal.
We tried this start with the same data, recipe and seed: its gates stayed near zero (at most 0.14 in the backbone and 0.24 in the action expert, against learned means of 0.31 and 0.33 with the half-open start), and GlanceDrive-static followed the human 0.7\,cm less closely on the first draw of \cref{tab:paiav}.
Each delta token is the output of the encoder plus the average of the newest frame's visual tokens over one of $4{\times}4$ image regions, and the output layer starts at zero, so that training begins from this pooled view.

\begin{figure}[t]
  \centering
  \includegraphics[width=\columnwidth]{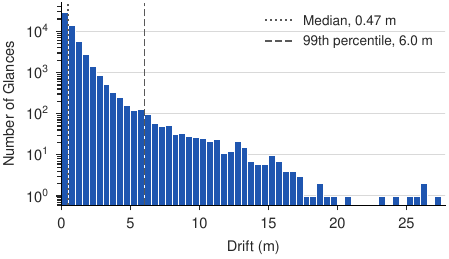}
  \caption{\textbf{The drift is heavy-tailed.} Histogram of the drift of the 56{,}580 Glances on the paired windows of the released Alpamayo~1.5, with a logarithmic count axis. Most Glances drift less than a meter, but a long tail reaches 27\,m.}
  \label{fig:supp_drift}
\end{figure}

\subsection{Gaze Policy}
\label{sec:supp_policy}

\paragraph{Paired windows.}
The two networks of the Gaze Policy (\cref{sec:gaze}) are trained on windows of $W=16$ timesteps from the 1{,}886 Gaze Policy clips, two windows per clip.
In each window, the frozen model takes a Look at timestep $0$, and at every later timestep $k=1,\dots,15$ we compute a Glance on the KV cache of that Look and, paired with it, a fresh Look.
We keep both plans, the decision scores, the inputs of \cref{tab:supp_inputs} and the human trajectory.
A Hold at timestep $k$ would keep the trajectory last predicted at some earlier timestep $r$, which is that of the Look for $r=0$ and that of the Glance at $r$ otherwise; we move it into the frame of the car at $k$ and shift it by $k-r$ waypoints, as at run time.
Every pair $(k,r)$ with $0\le r<k$ is one training sample, 120 per window and 452{,}640 in total.

\paragraph{Inputs.}
\Cref{tab:supp_inputs} lists the 38 inputs of both networks for a sample $(k,r)$.
They are exactly what the deployed policy sees at timestep $k$ when the plan of timestep $r$ is the last computed one, and all of them are known before the timestep runs.

\paragraph{Drift network.}
The drift network predicts the drift $d_k$ of a Glance, the mean distance over the $H=64$ waypoints (6.4\,s) between the plans of the Glance and of the fresh Look at timestep $k$; it needs no human trajectory.
The drift is heavy-tailed (\cref{fig:supp_drift}): on the paired windows, its median is 0.47\,m, its 99th percentile 6.0\,m and its largest value 27\,m, typically when the fresh Look would switch to another decision.
The network therefore regresses $\log(d_k+\epsilon)$, clipped to $[-2,5]$, with $\epsilon=5$\,cm.
The logarithm makes errors relative, so that a prediction twice too large costs about the same at 0.5\,m and at 5\,m, and the offset of 5\,cm makes all drifts of a few centimeters look alike: drifts of this size are within numerical noise and carry no information about the scene.
It is trained with the Huber loss with threshold 1 on the difference between prediction and target, which is quadratic up to a factor of $e\approx2.7$ and linear beyond, so the rare drifts of several meters do not dominate the gradient while typical drifts are fitted as precisely as with a squared error.
The drift is unsigned on purpose: a Glance plans closer to the human than the fresh Look at 40\% of the timesteps, but which of the two is closer can hardly be predicted from the inputs (rank correlation 0.10 out of fold, against 0.52 for the size of the drift), and a budget on the signed error made the replay take a Look every $k_{\min}$ timesteps.

\paragraph{Hold network.}
A Hold at timestep $k$ keeps the trajectory of an earlier timestep $r$, and the hold network predicts whether this is clearly worse than a Glance at $k$.
The error of each option is the mean distance over the waypoints between its plan and the human trajectory, and its extra error $e(\cdot)$ is that error minus the error of the fresh Look at $k$.
The label is $1$ when $e(\text{Hold})-e(\text{Glance})>\mu$, and the network is trained with the binary cross-entropy, so that its output estimates the probability that the Hold is clearly worse.
The margin $\mu=15$\,cm sets what ``clearly worse'' means.
It is about the error that a Glance itself makes one timestep after a Look (median $|e(\text{Glance})|$ of 16\,cm): a Hold within $\mu$ of the Glance is as close to the human as the accuracy of the Glance can tell, while a Hold beyond it has fallen behind the scene.
With this margin, 45\% of the samples are labeled $1$, so the two classes are balanced, and in the replay below, the cost of GlanceDrive-dynamic at matched accuracy changes only within the noise of the fit for $\mu$ from 10 to 40\,cm.
At run time, the car holds when this probability is below the threshold $\tau$ of \cref{eq:rule}: a larger $\tau$ accepts Holds that are more likely to be clearly worse and so gives more Holds; $\tau$ is chosen by the replay together with the budget.

\paragraph{Training.}
Both networks are MLPs with the same shape, $38\to128\to128\to1$ with GELU activations and dropout $0.1$ after the first layer, on inputs standardized with the training mean and standard deviation.
We train them with AdamW at a constant learning rate of $10^{-3}$, weight decay $0.01$ and batches of 2{,}048 samples for 12 epochs.
To choose the settings, we first train five copies of each network, each without one of five folds of clips, so that every sample receives an output from networks that never saw its clip.
These out-of-fold outputs reach an AUC of 0.71 for the hold network and a rank correlation of 0.52 between predicted and true drift (nuReasoning: 0.65 and 0.54).
After the settings are chosen, both networks are refit on all samples.

\paragraph{Replay and settings.}
A replay simulates \cref{eq:rule} on the paired windows without running the VLA.
In each window it starts after the Look at timestep $0$ with an empty budget and, for $k=1,2,\dots$, adds the predicted drift to the budget, ends the cycle with a Look if $k\ge k_{\max}$ or if $k\ge k_{\min}$ and $S>B$, and otherwise holds if the hold probability is below $\tau$ and glances if not.
It adds the recorded extra error of the chosen option and its measured time on one H100; a Hold costs nothing itself, but the next inference also encodes its frames.
The mean cost and the mean extra error over all timesteps of all windows score one setting, and the same replay scores GlanceDrive-static.
We replay a grid of budgets and thresholds and choose GlanceDrive-dynamic as the cheapest setting whose extra error is at most $\eta=1$\,cm above that of GlanceDrive-static (\cref{tab:supp_settings}).
One centimeter is below the run-to-run variation of a driving model that samples its plans: on the PhysicalAI-AV validation clips, the minADE$_1$ of FlashDrive has a standard deviation of 1.7\,cm over six seeds.
A Look comes at the earliest $k_{\min}=4$ timesteps after the last one, the time that one Look takes on the H100 rounded up, and at the latest $k_{\max}=16$ timesteps after it, the first age of a KV cache that the Glance model has not seen in training, which covers ages 0 to 15.
\Cref{sec:supp_tradeoff} shows what this choice gives on the validation clips, next to other settings of the Gaze Policy and to fixed rhythms.

\begin{figure}[t]
  \centering
  \includegraphics[width=\columnwidth]{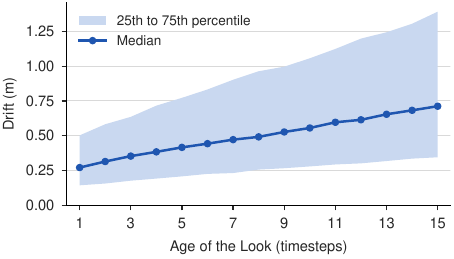}
  \caption{\textbf{Drift and accuracy against the age of the Look}, released Alpamayo~1.5. (a)~Drift of the Glances on the paired windows: median and interquartile range of the 3{,}772 Glances at each age. (b)~Error to the human trajectory (mean distance over the waypoints) of a fresh Look, a Glance and an update without delta tokens at the same timestep, on 300 paired windows.}
  \label{fig:supp_drift_age}
\end{figure}

\paragraph{Drift over time and the budget.}
The drift grows with the age of the Look (\cref{fig:supp_drift_age}(a)): its median grows steadily from 0.27\,m one timestep after the Look to 0.71\,m fifteen timesteps after it, and its 75th percentile from 0.50 to 1.39\,m.
Accuracy degrades gradually rather than after a few steps (\cref{fig:supp_drift_age}(b)): against the human trajectory, a Glance stays within 0.12\,m of a fresh Look up to three timesteps after the Look and within about 0.25\,m up to ten, while an update that reads only the new egomotion, without delta tokens, loses 0.27\,m by the third timestep and 1.4\,m by the fifteenth.
The budget of GlanceDrive-dynamic on PhysicalAI-AV, $B=0.90$\,m, thus amounts to about three typical Glances: the measured drifts of a window add up to it within three Glances in 56\% of the windows, and stay below it for all 15 timesteps in 4\%.
In practice, the budget triggers every Look and $k_{\max}$ none.
On the validation clips of \cref{tab:paiav}, 83\% of the Looks come at $k_{\min}$, by which time the predicted drifts already exceed the budget, the drift network postpones the other 17\% by one to ten timesteps, and no Look waits until $k_{\max}$; in the 913 AlpaSim drives of \cref{tab:alpasim_nodelay}, the shares are 78\% and 22\%, again with no Look at $k_{\max}$.

\begin{table}[t]
  \centering
  \caption{\textbf{Choosing GlanceDrive-dynamic by replay} on the paired windows of each benchmark, with out-of-fold networks.
  Extra error is the replayed mean per timestep; latency is measured on one H100 (\cref{tab:paiav,tab:nureasoning,tab:calls}).
  GlanceDrive-static takes a Look every 4th timestep; GlanceDrive-dynamic is the cheapest setting whose extra error is at most that of GlanceDrive-static plus $\eta=1$\,cm.
  The restricted policies of \cref{tab:calls} follow the same rule with $\tau=0$ (never hold) or $\tau>1$ (never glance), on a second replay with refitted out-of-fold networks; no budget brings Looks + Holds within $\eta$ of GlanceDrive-static, so it takes its most accurate setting.}
  \label{tab:supp_settings}
  \small
  \setlength{\tabcolsep}{3pt}
  \begin{tabular}{@{}lcccc@{}}
    \toprule
    \multirow{2}{*}{Version} & \multirow{2}{*}{$B$ (m)} & \multirow{2}{*}{$\tau$} & Latency & Extra error \\
    & & & (ms) & (cm) \\
    \midrule
    \multicolumn{5}{@{}l}{\emph{PhysicalAI-AV}} \\
    GlanceDrive-static    & --   & --    & 166 & 4.04 \\
    GlanceDrive-dynamic   & 0.90 & 0.275 & 137 & 5.00 \\
    Looks + Glances & 1.12 & 0     & 161 & 4.86 \\
    Looks + Holds   & 0.59 & $>1$  & 101 & 10.24 \\
    \midrule
    \multicolumn{5}{@{}l}{\emph{nuReasoning}} \\
    GlanceDrive-static  & --   & --    & 193 & 5.20 \\
    GlanceDrive-dynamic & 1.42 & 0.05  & 160 & 6.10 \\
    \bottomrule
  \end{tabular}
\end{table}

\subsection{One-Pass Decide}
\label{sec:supp_opd}

The decision set of One-Pass Decide (\cref{sec:opd}) contains 82 phrases for the released Alpamayo~1.5, collected from its own reasoning on PhysicalAI-AV training clips, and 56 for the model fine-tuned on nuReasoning, whose reasoning combines a speed decision with a lateral one.
For the released model, the frozen model writes its reasoning at every timestep of the training windows of the Glance model and the Gaze Policy, 77{,}720 sentences on 3{,}886 training clips, and each sentence is cut before its first clause boundary, such as ``because'', ``since'', ``to avoid'' or a comma.
This gives 423 distinct decision phrases, of which we keep the 82 that the model writes in at least five clips.
We do not merge near-duplicate phrases, such as ``Nudge left'' and ``Nudge to the left'': both stay in the set, and the model scores each as it would write it.
For the fine-tuned model, the set follows from its training data: every reasoning starts with one of eight speed decisions combined with one of seven lateral ones.
Each phrase keeps only the decision part of a sentence of the reasoning, such as ``Keep distance to the lead vehicle'', and the end-of-decision tokens $\mathcal{T}(v)$ of \cref{eq:opd} leave out every token that continues another phrase of the set.
Since each tree token sits at the position it would have if the model had written it, its output is the model's exact next-token distribution after its prefix, and on the path of the chosen phrase the KV entries of the end-of-reasoning tokens are those of a reasoning that consists of this phrase alone.
A Look scores the whole decision set and keeps its eight most likely decisions; a Glance scores only these eight with a small tree after its new tokens.

\subsection{Inference Engine}
\label{sec:supp_engine}

Our engine runs the unchanged 16-bit weights of the VLA with CUDA graphs, compiled kernels and a static KV cache, and it encodes each camera frame once, when the frame arrives.
Its action expert uses the step caching of FlashDrive~\cite{s-flashdrive}, which runs eight flow steps instead of ten and reuses the velocity of the third step for the next four, and it starts from zero instead of random noise (the noise-free planner).
Alpamayo~1.5 runs as released by NVIDIA, without CUDA graphs, and FlashDrive with its own released code.
The 16-bit model of GlanceDrive fits on the 24\,GB RTX 4090 with memory measures that leave the output unchanged, mainly: since One-Pass Decide reads only a fixed set of words, the engine keeps only the 4{,}166 of the 155{,}697 rows of the input word table that the prompt and the decision set use, and it fuses the Glance adapters in CPU memory and packs all weights into one GPU buffer.

\section{Experimental Setup}
\label{sec:supp_setup}

\subsection{Data}
\label{sec:supp_data}

All learned parts of GlanceDrive are trained on training splits only, and no setting is tuned on validation or test data.
For the released Alpamayo~1.5, we use two disjoint groups of clips from the training split of PhysicalAI-AV~\cite{s-physicalai_av}, one for the Glance model and one for the Gaze Policy, so that the policy learns from Glances on clips the Glance model has never seen (\cref{tab:supp_splits}).
The open-loop evaluation follows the protocol of FlashDrive~\cite{s-flashdrive}: 100 clips of the validation split, on which nothing is trained.
For the first draw, we take 10 data chunks of the validation split, evenly spaced in the list of chunks, and draw 10 clips from each at random, leaving out the clips of NVIDIA's own test list.
One chunk holds the clips of one country, so the second and third draws each take 10 other chunks, drawn at random among the chunks that no earlier draw used, and 10 clips from each in the same way; the three draws share no chunk and no clip.
Each clip is streamed at 10\,Hz for 12\,s, and every timestep except the first is scored, 11{,}900 timesteps per draw.
\Cref{sec:supp_openloop} gives the results of each draw.
On nuReasoning~\cite{s-nureasoning}, Alpamayo~1.5 is fine-tuned on the training split, and its Glance model and Gaze Policy are trained on nuReasoning training clips in the same way; all 1{,}000 validation clips are used for evaluation.
In AlpaSim~\cite{s-alpasim}, we drive all 913 public scenes, one drive per scene.

\begin{table}[t]
  \centering
  \caption{\textbf{Data used by each part (released Alpamayo~1.5).} A window is a run of consecutive timesteps at 10\,Hz.}
  \label{tab:supp_splits}
  \small
  \setlength{\tabcolsep}{4pt}
  \resizebox{\ifdim\width>\columnwidth\columnwidth\else\width\fi}{!}{%
  \begin{tabular}{@{}llrl@{}}
    \toprule
    Use & Split & Clips & Windows \\
    \midrule
    Glance model & train & 2{,}000 & 4{,}000 of 16 timesteps \\
    Gaze Policy & train, disjoint & 1{,}886 & 3{,}772 of 16 timesteps \\
    Open-loop test & validation & 3 $\times$ 100 & 12\,s per clip \\
    \bottomrule
  \end{tabular}}
\end{table}

\subsection{Metrics}
\label{sec:supp_metrics}

\paragraph{Six plans on PhysicalAI-AV.}
Both minADEs are computed over the whole plan of each model, 6.4\,s for Alpamayo~1.5 and 5\,s for Qwen-Drive-1.0, so their values compare only within one model.
For minADE$_6$, every method makes six plans per timestep, each from its own sampled reasoning or decision and its own random noise, as the released model does.
The code of FlashDrive draws its six plans from a single reasoning, so we run it with six seeds and take the best of the six runs; its minADE$_1$ is the mean over the runs.
For GlanceDrive, the six decisions are drawn from the scores of One-Pass Decide with the sampling settings of the released model, and a Hold keeps the six trajectories of the last Look or Glance.

\paragraph{Planning score on nuReasoning.}
The planning score is $\text{NPS}=\text{NC}\times\text{DA}\times(0.3\,\text{EP}+0.2\,\text{CF}+0.5\,\text{HL})$, where NC is the absence of at-fault collisions, DA staying on the drivable area, EP the progress relative to the human, CF comfort and HL the closeness to the human's position after 5\,s, all from 0 to 100; ADE and FDE are the average and final (5\,s) distances to the human path~\cite{s-nureasoning}.

\paragraph{Start phases on nuReasoning.}
nuReasoning scores one plan per clip, at its key frame.
GlanceDrive-static is scored as the mean over the four ages that the key frame can have in its rhythm, from a Look at the key frame to a Glance three timesteps after one.
The dynamic version is streamed from four start points before the key frame, so that its key frame also falls at every position of its Look cycle, and its scores are averaged over them.

\subsection{Closed-Loop Protocol}
\label{sec:supp_closedloop}

\paragraph{Setup.}
Every drive lasts 20\,s at 10\,Hz.
For the first 1.7\,s, AlpaSim moves the car along the human trajectory without calling the driver, and scoring starts when the driver takes over.
The other road users replay their recorded trajectories and do not react to the car, and every inference returns one plan, which the controller of AlpaSim tracks.
Alpamayo~1.5 receives no route; Qwen-Drive-1.0 reads a navigation command, which we take from AlpaSim's route as its training data defines it.
All five methods drive the same scenes with the same version and settings of the simulator and see the same inputs as the original model: the last four frames of four cameras and 1.6\,s of egomotion history.
Driving 100 of the scenes again on the same GPU gives bit-identical drives for both versions of GlanceDrive, whose plans are deterministic; the three baselines sample their plans, and each drives every scene once.

\paragraph{Scoring rules.}
AlpaSim scores every timestep after the first 1.7\,s and summarizes a drive by whether each event occurred, its largest distances to the human and its lowest relative progress.
Following Alpamayo~\cite{s-alpamyo-r1}, we apply both scoring rules of AlpaSim, as AlpaSim's own summary does: a drive is scored until its first collision or off-road event (rule~1), and until the first timestep at which the car is 4\,m from the human trajectory (rule~2), whichever comes first.
The 4\,m limit of rule~2 leaves out what happens after the car has left the path of the human; a car that drives slower than the human is not affected, since the limit measures the distance to the human's path, not to the human's position.
The AlpaSim score is the distance driven per incident, as in Alpamayo~\cite{s-alpamyo-r1}: the kilometers driven by all drives divided by the number of drives with a collision or an off-road event (all), or with an at-fault collision or an off-road event (at fault).

\paragraph{Offline and real time.}
Offline, as in prior work, AlpaSim waits for every plan, and the plan reaches the car at once (\cref{tab:alpasim_nodelay}).
For the real-time drives of \cref{tab:alpasim_rt}, each model runs on an RTX PRO 6000 of a workstation, and the renderer and physics of AlpaSim run on another GPU of the same machine.
AlpaSim still waits for every inference, but its plan reaches the car only once the measured time of the inference has passed in simulated time, and until then the car follows its previous plan.
FlashDrive keeps every frame in its streaming cache, so before its next inference it processes the frames that it skipped while busy, up to the last three, and this time is added to that inference; GlanceDrive encodes the skipped frames that it needs inside its next Look or Glance.
The Gaze Policy counts the timesteps since the last Look from the end of that Look.

\subsection{Latency Measurement}
\label{sec:supp_latency}

Latency is the model time per timestep at batch size 1, from the arrival of the new camera frames to the plan being ready, with the GPU synchronized.
All H100 latencies come from the same H100 PCIe GPU, with only one timing process on the machine at a time.
On it, every method makes one pass over all 100 PhysicalAI-AV validation clips of the first draw, or over 100 nuReasoning validation clips; we average the timed inferences of each clip and report the mean and the standard deviation across clips.
Each clip is streamed for a few seconds from its middle: the first timesteps warm up the caches, and the following ones are timed.
For GlanceDrive-dynamic, the CPU time of the Gaze Policy is included.
The rows of \cref{tab:ablation} that write their reasoning are timed with greedy decoding, whose reasoning is as long as the sampled one of their accuracy runs.
In AlpaSim, the latency of \cref{tab:alpasim_nodelay} is the wall-clock time of a whole simulation step, which renders the cameras and runs the inference, the controller and the physics.
We time 20 scenes with one drive at a time and the renderer, the physics and the model on this H100, and report the mean and the standard deviation across scenes; rendering, control and physics take about 130\,ms of every step for every method.
On the edge and workstation GPUs (\cref{fig:devices}), every method makes two passes over all 100 validation clips, one pass in each order, and we report the mean and the standard deviation across clips of the two passes together.
The Jetson Thor is a Jetson AGX Thor developer kit with JetPack~7, in its MAXN power mode.

\section{Additional Results}
\label{sec:supp_results}

\subsection{PhysicalAI-AV}
\label{sec:supp_openloop}

\Cref{tab:supp_draws} gives the results of each of the three draws of 100 PhysicalAI-AV clips that \cref{tab:paiav} averages.
In every draw, both versions of GlanceDrive plan closer to the human than every baseline in minADE$_1$.
On Qwen-Drive-1.0 (\cref{tab:paiav}), GlanceDrive stays within 1.5\,cm of the original model in minADE$_1$, while its minADE$_6$ is 1.8 and 2.6\,cm higher (1.072 and 1.080 against 1.054\,m).

\begin{table}[t]
  \centering
  \caption{\textbf{Open-loop planning on each draw of 100 PhysicalAI-AV clips}, released Alpamayo~1.5; \cref{tab:paiav} reports the mean and standard deviation over the three draws.}
  \label{tab:supp_draws}
  \small
  \setlength{\tabcolsep}{4pt}
  \resizebox{\ifdim\width>\columnwidth\columnwidth\else\width\fi}{!}{%
  \begin{tabular}{lcccccc}
    \toprule
    \multirow{2}{*}{Method} & \multicolumn{3}{c}{minADE$_1$ (m)$\downarrow$} & \multicolumn{3}{c}{minADE$_6$ (m)$\downarrow$} \\
    \cmidrule(lr){2-4} \cmidrule(lr){5-7}
    & Draw 1 & Draw 2 & Draw 3 & Draw 1 & Draw 2 & Draw 3 \\
    \midrule
    Alpamayo~1.5~\cite{s-alpamyo-r1} & 2.013 & 1.736 & 1.602 & 0.928 & 0.789 & 0.708 \\
    FlashDrive~\cite{s-flashdrive}   & 1.947 & 1.645 & 1.553 & 0.995 & 0.833 & 0.782 \\
    FlashDrive (16-bit)~\cite{s-flashdrive}            & 1.920 & 1.637 & 1.544 & 0.981 & 0.824 & 0.775 \\
    \midrule
    \rowcolor{cvprblue!10}
    GlanceDrive-static                   & 1.672 & 1.438 & 1.245 & 0.957 & 0.823 & 0.728 \\
    \rowcolor{cvprblue!10}
    GlanceDrive-dynamic                  & 1.683 & 1.441 & 1.250 & 0.964 & 0.838 & 0.743 \\
    \bottomrule
  \end{tabular}}
\end{table}

\paragraph{NVIDIA's test list.}
As a second check, \cref{tab:supp_gold} scores all methods, again with the released Alpamayo~1.5, on NVIDIA's own test list of 644 PhysicalAI-AV clips, each once, at the moment that the list gives (5.1\,s into the clip).
The original model, which keeps no state between inferences, plans at that moment only; FlashDrive and GlanceDrive are streamed to it from a start between 1.7 and 2.0\,s, so that the moment falls at every position of the rhythm of Looks.
With one moment per clip, this set scores far fewer plans than one of our draws (644 against 11{,}900), and we keep it as a check rather than as the main test.
Its results agree with \cref{tab:paiav}: GlanceDrive plans 0.42\,m closer to the human than FlashDrive in minADE$_1$ (95\% interval 0.34 to 0.51\,m, from a bootstrap over clips) and 0.47\,m closer than the original model, and in minADE$_6$ both versions of GlanceDrive are within 1\,cm of the original model and 5 to 6\,cm ahead of FlashDrive, differences that are not significant on 644 clips.

\begin{table}[t]
  \centering
  \caption{\textbf{Open-loop planning on NVIDIA's test list} of 644 PhysicalAI-AV clips, released Alpamayo~1.5, one scored moment per clip (5.1\,s); six plans per method as in \cref{tab:paiav} (\cref{sec:supp_metrics}).}
  \label{tab:supp_gold}
  \small
  \setlength{\tabcolsep}{4pt}
  \begin{tabular}{lcc}
    \toprule
    Method & minADE$_1$ (m)$\downarrow$ & minADE$_6$ (m)$\downarrow$ \\
    \midrule
    Alpamayo~1.5~\cite{s-alpamyo-r1} & 1.984 & 0.893 \\
    FlashDrive~\cite{s-flashdrive}   & 1.934 & 0.948 \\
    FlashDrive (16-bit)~\cite{s-flashdrive}            & 1.922 & 0.965 \\
    \midrule
    \rowcolor{cvprblue!10}
    GlanceDrive-static                   & 1.512 & 0.888 \\
    \rowcolor{cvprblue!10}
    GlanceDrive-dynamic                  & 1.513 & 0.900 \\
    \bottomrule
  \end{tabular}
\end{table}

\subsection{AlpaSim}
\label{sec:supp_cl_results}

As in Alpamayo~\cite{s-alpamyo-r1}, we score every closed-loop drive with both rules of AlpaSim~\cite{s-alpasim}: a drive is scored until its first collision or off-road event, and until the car is 4\,m away from the human trajectory (\cref{sec:supp_closedloop}).

\paragraph{Distances, progress and wrong lane.}
\Cref{tab:supp_alpasim} also gives the metrics of FlashDrive that \cref{tab:alpasim_nodelay} leaves out: the largest distance to the human's position at the same time ($D_{\text{loc}}$), the lowest progress relative to the human ($P_{\text{rel}}$) and the fraction of drives in the wrong lane.
We leave out the largest distance to the human trajectory ($D_{\text{traj}}$), since scoring stops once it reaches 4\,m.
$D_{\text{loc}}$ and $P_{\text{rel}}$ depend on speed: FlashDrive drives slightly faster than GlanceDrive and stays closer to the human's position at the same time.
Qwen-Drive-1.0 drives at about half the speed of Alpamayo~1.5 (5.7 against 10.8\,m/s on average) and falls far behind the human ($D_{\text{loc}}$ of 36\,m).
The wrong-lane flag marks a timestep at which any lane under the center of the car points more than $120^\circ$ away from its heading; as AlpaSim's code notes, it gives many false positives at intersections, where lanes of all directions overlap.
In real time, scoring stops much sooner for the slower models: the baselines drive 94 to 144\,m before it stops on average, against 170 and 169\,m for GlanceDrive.
Since the scored part of a drive differs this much between the methods, \cref{tab:alpasim_rt} leaves out these metrics.

\begin{table}[t]
  \centering
  \caption{\textbf{Closed-loop metrics that \cref{tab:alpasim_nodelay} leaves out}, on the same 913 AlpaSim drives and with the same scoring.}
  \label{tab:supp_alpasim}
  \footnotesize
  \setlength{\tabcolsep}{4pt}
  \begin{tabular}{@{}lccc@{}}
    \toprule
    Method & $D_{\text{loc}}\downarrow$ & $P_{\text{rel}}\uparrow$ & Wrong lane$\downarrow$ \\
    \midrule
    Alpamayo~1.5~\cite{s-alpamyo-r1}                & 19.6             & \underline{0.89} & 0.275             \\
    \quad + FlashDrive~\cite{s-flashdrive}           & \textbf{18.3}    & \textbf{0.91}    & 0.301             \\
    \quad + FlashDrive (16-bit)~\cite{s-flashdrive}  & \underline{18.9} & \textbf{0.91}    & 0.304             \\
    \rowcolor{cvprblue!10}
    \quad + GlanceDrive-static                      & 20.2             & \underline{0.89} & \textbf{0.271}    \\
    \rowcolor{cvprblue!10}
    \quad + GlanceDrive-dynamic                     & 19.9             & \underline{0.89} & \underline{0.274} \\
    \midrule
    Qwen-Drive-1.0~\cite{s-qwendrive}               & \textbf{36.1}    & \textbf{0.69}    & 0.272             \\
    \rowcolor{cvprblue!10}
    \quad + GlanceDrive-static                      & 37.4             & \underline{0.68} & \underline{0.264} \\
    \rowcolor{cvprblue!10}
    \quad + GlanceDrive-dynamic                     & \underline{36.9} & \underline{0.68} & \textbf{0.262}    \\
    \bottomrule
  \end{tabular}
\end{table}

\paragraph{Collisions and plan deviation.}
Every collision in our drives is either at fault, with the front or side of the car, or a rear-end collision.
Since the other road users replay their recorded trajectories, a car that falls behind the human can be hit from behind.
In \cref{tab:alpasim_nodelay}, rear-end collisions are 66 of the 88 collisions of the original model, 74 of 92 and 70 of 87 for GlanceDrive-static and GlanceDrive-dynamic, and 35 of 73 and 38 of 87 for FlashDrive and FlashDrive (16-bit); for Qwen-Drive-1.0, they are 259 of 365, and 285 of 376 and 294 of 392 with GlanceDrive.
The plans of GlanceDrive change little from one timestep to the next because of the noise-free planner, not because of Glances and Holds.
In drives on a subset of 100 scenes with the same setting, the plan deviation is 0.29 for the original model, 0.25 for FlashDrive, 0.08 for the model that takes a Look at every timestep with the noise-free planner, and 0.07 for GlanceDrive-static.

\paragraph{Inference in real time.}
In the real-time drives of \cref{tab:alpasim_rt}, the original model needs 721\,ms per inference and plans on only one frame in seven, and FlashDrive needs 354\,ms, or 462\,ms without its quantization, against 113 and 126\,ms for GlanceDrive-static and GlanceDrive-dynamic.
GlanceDrive-dynamic needs slightly more time per inference than GlanceDrive-static, because a Look or a Glance after Holds also encodes the frames that were held, but it runs inference on 50\% of the frames instead of 79\% and keeps the GPU busy 63\% of the time instead of 89\%.

\paragraph{Offline on the RTX PRO 6000.}
The subscripts of \cref{tab:alpasim_rt} compare each method with its offline drives of the same 913 scenes on the same RTX PRO 6000, which \cref{tab:supp_offline} lists.
Offline, the methods drive on this GPU as on the H100 of \cref{tab:alpasim_nodelay}: the original model, for example, has an at-fault collision rate of 0.027 and an off-road rate of 0.085, against 0.024 and 0.095 on the H100.
In real time, the baselines collide and leave the road more often, while the rates of GlanceDrive change by at most 0.021.

\begin{table}[t]
  \centering
  \caption{\textbf{Offline driving in AlpaSim on the RTX PRO 6000}: the 913 scenes of \cref{tab:alpasim_rt} driven offline on the same GPU, scored as in \cref{tab:alpasim_rt}; the reference of its subscripts.}
  \label{tab:supp_offline}
  \small
  \setlength{\tabcolsep}{3pt}
  \resizebox{\ifdim\width>\columnwidth\columnwidth\else\width\fi}{!}{%
  \begin{tabular}{lcccccc}
    \toprule
    \multirow{2}{*}{Method} & \multicolumn{2}{c}{Collision$\downarrow$} & Off- & Plan & \multicolumn{2}{c}{AlpaSim score (km)$\uparrow$} \\
    \cmidrule(lr){2-3}\cmidrule(l){6-7}
    & all & at fault & road$\downarrow$ & dev.$\downarrow$ & all & at fault \\
    \midrule
    Alpamayo~1.5~\cite{s-alpamyo-r1}       & 0.108 & 0.027 & 0.085 & 0.26 & 0.81 & 1.40 \\
    \quad + FlashDrive~\cite{s-flashdrive} & 0.099 & 0.053 & \underline{0.080} & 0.21 & \underline{0.94} & 1.27 \\
    \quad + FlashDrive (16-bit)~\cite{s-flashdrive} & \textbf{0.093} & 0.056 & \textbf{0.077} & 0.21 & \textbf{0.99} & 1.27 \\
    \midrule
    \rowcolor{cvprblue!10}
    \quad + GlanceDrive-static           & 0.103 & \underline{0.024} & 0.091 & \underline{0.06} & 0.86 & \underline{1.45} \\
    \rowcolor{cvprblue!10}
    \quad + GlanceDrive-dynamic          & \underline{0.094} & \textbf{0.018} & 0.088 & \textbf{0.05} & 0.92 & \textbf{1.59} \\
    \bottomrule
  \end{tabular}}
\end{table}

\subsection{Cross-Device Deployment}
\label{sec:supp_devices}

\Cref{tab:supp_devices} gives the latencies of \cref{fig:devices} with their standard deviations across clips, and \cref{tab:supp_memory} the peak GPU memory of the 16-bit models on the Jetson Thor while they drive 20 of the 100 test clips: both versions of GlanceDrive need about 1\,GiB more than the original model and 2\,GiB less than FlashDrive (16-bit).

\begin{table}[t]
  \centering
  \caption{\textbf{Cross-device deployment}: latency on the edge and workstation GPUs of \cref{fig:devices} in ms per timestep, mean $\pm$ SD across the clips of both passes, with the speed-up over the original model on the same GPU in parentheses. OOM: out of memory.}
  \label{tab:supp_devices}
  \small
  \setlength{\tabcolsep}{3pt}
  \resizebox{\ifdim\width>\columnwidth\columnwidth\else\width\fi}{!}{%
  \begin{tabular}{lccc}
    \toprule
    Method & RTX 4090 & Jetson Thor & RTX PRO 6000 \\
    \midrule
    Alpamayo~1.5~\cite{s-alpamyo-r1}   & 1{,}056\pmsd{77}                     & 3{,}098\pmsd{265}                    & 701\pmsd{58}                        \\
    FlashDrive~\cite{s-flashdrive}     & 219\pmsd{37} (4.82$\times$)          & 822\pmsd{112} (3.77$\times$)         & 167\pmsd{30} (4.19$\times$)         \\
    FlashDrive (16-bit)~\cite{s-flashdrive}              & OOM                                  & 813\pmsd{183} (3.81$\times$)         & 203\pmsd{46} (3.46$\times$)         \\
    \rowcolor{cvprblue!10}
    GlanceDrive-static                     & 187\pmsd{4} (\textbf{5.66$\times$})  & 499\pmsd{18} (\textbf{6.20$\times$}) & 110\pmsd{3} (\textbf{6.40$\times$}) \\
    \rowcolor{cvprblue!10}
    GlanceDrive-dynamic                    & 155\pmsd{30} (\textbf{6.83$\times$}) & 399\pmsd{89} (\textbf{7.77$\times$}) & 91\pmsd{18} (\textbf{7.70$\times$}) \\
    \bottomrule
  \end{tabular}}
\end{table}

\begin{table}[t]
  \centering
  \caption{\textbf{Cross-device deployment}: peak GPU memory on the Jetson Thor, the most memory that PyTorch holds on the GPU while the 16-bit models drive 20 test clips.}
  \label{tab:supp_memory}
  \small
  \begin{tabular}{lc}
    \toprule
    Method & Peak memory (GiB) \\
    \midrule
    Alpamayo~1.5~\cite{s-alpamyo-r1} & 21.9 \\
    FlashDrive (16-bit)~\cite{s-flashdrive}            & 25.1 \\
    \rowcolor{cvprblue!10}
    GlanceDrive-static                   & 23.0 \\
    \rowcolor{cvprblue!10}
    GlanceDrive-dynamic                  & 22.9 \\
    \bottomrule
  \end{tabular}
\end{table}

\subsection{Qualitative Results}
\label{sec:supp_qualitative}

\begin{figure*}[t]
  \centering
  \includegraphics[width=\textwidth]{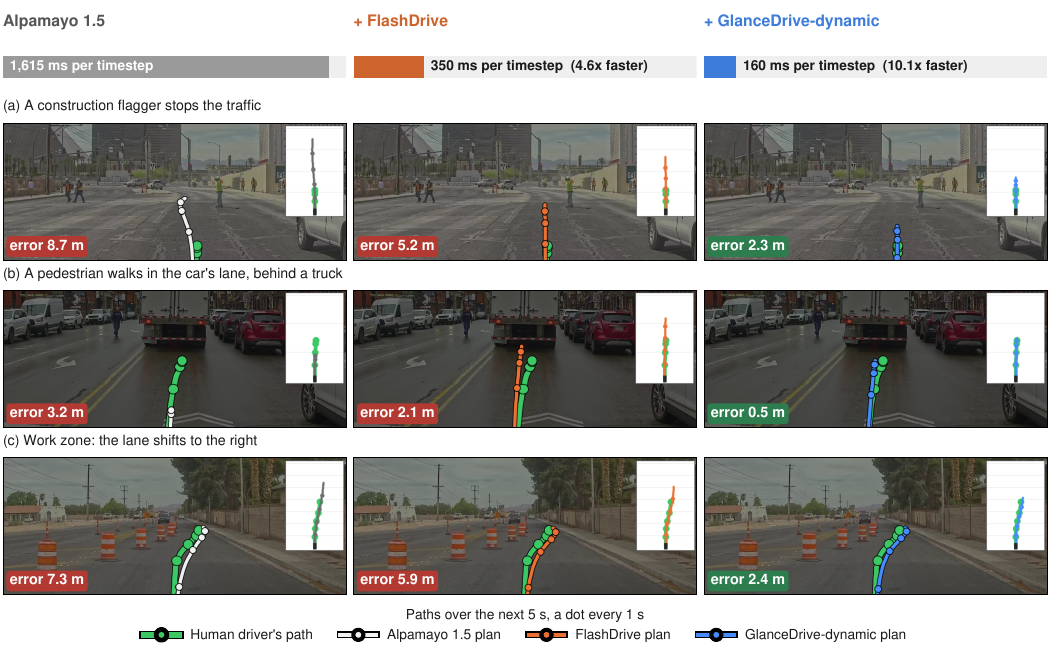}
  \caption{\textbf{Qualitative results on nuReasoning}: three long-tail validation scenes (rows) at the moment that the benchmark scores, with the plan of each method (columns) for the next 5\,s, the human driver's path and the error of the plan, its mean distance to the human's path. Above each column, its latency per timestep on one H100 (\cref{tab:nureasoning}).}
  \label{fig:supp_qualitative}
\end{figure*}

\Cref{fig:supp_qualitative} shows the plans that the runs of \cref{tab:nureasoning} score in three long-tail validation scenes.
We chose the scenes to show cases in which GlanceDrive plans closer to the human than both baselines; it does not in every scene, and \cref{tab:nureasoning} gives the averages over all 1{,}000 clips.
In each, the plan of GlanceDrive-dynamic stays closest to the human's path.
In (a), a flagger stops the traffic: the human drives 11\,m in the next 5\,s and GlanceDrive plans 17\,m, while FlashDrive and Alpamayo~1.5 plan 27 and 35\,m, toward the flagger.
In (b), a pedestrian walks in the car's lane behind a truck: the human drives 14\,m and GlanceDrive plans 15\,m, while Alpamayo~1.5 stops after 9\,m and FlashDrive plans 22\,m.
In (c), the lane shifts to the right through a work zone: the human drives 38\,m and GlanceDrive plans 42\,m, while FlashDrive and Alpamayo~1.5 speed up to 51 and 54\,m.
GlanceDrive-dynamic reaches these plans in 160\,ms per timestep on average, 10.1 times less than Alpamayo~1.5 and 2.2 times less than FlashDrive.

\section{Additional Ablations}
\label{sec:supp_ablations}

\subsection{Gated Attention}
\label{sec:supp_gate}

To isolate the gate of \cref{eq:gate}, we train a second Glance model with the same data, recipe and seed, in which the delta tokens simply join the same softmax as the memory, and drive both with GlanceDrive-static on 100 scenes of AlpaSim (\cref{tab:supp_gate}).
We take a Look every 4 timesteps, as in the paper, and every 8, so that the Glances run longer.
With the gate, the car drives farther per incident and its plans change less from one timestep to the next with both rhythms: 1.27 and 1.01\,km per incident against 0.97 and 0.71\,km with shared attention, 31 and 42\% farther, and a plan deviation of 0.065 and 0.059 against 0.072 and 0.070.
The rates of collisions and off-road events differ by at most three of the 100 drives.

\begin{table}[t]
  \centering
  \caption{\textbf{Gated attention against one shared attention} for the delta tokens: GlanceDrive-static on Alpamayo~1.5 in AlpaSim, 100 scenes, scored as in \cref{tab:alpasim_nodelay}. Both Glance models use the same data, recipe and seed.}
  \label{tab:supp_gate}
  \small
  \setlength{\tabcolsep}{4pt}
  \resizebox{\ifdim\width>\columnwidth\columnwidth\else\width\fi}{!}{%
  \begin{tabular}{llcccccc}
    \toprule
    \multirow{2}{*}{Look} & \multirow{2}{*}{Attention} & \multicolumn{2}{c}{Collision$\downarrow$} & Off- & Plan & \multicolumn{2}{c}{AlpaSim score (km)$\uparrow$} \\
    \cmidrule(lr){3-4}\cmidrule(lr){7-8}
    & & all & at fault & road$\downarrow$ & dev.$\downarrow$ & all & at fault \\
    \midrule
                                & shared       & 0.09          & 0.02          & 0.07          & 0.072          & 0.97          & 1.73          \\
    \rowcolor{cvprblue!10}
    \multirow{-2}{*}{every 4}   & gated (ours) & \textbf{0.07} & \textbf{0.01} & \textbf{0.06} & \textbf{0.065} & \textbf{1.27} & \textbf{2.36} \\
    \midrule
                                & shared       & 0.11          & 0.02          & 0.10          & 0.070          & 0.71          & 1.25          \\
    \rowcolor{cvprblue!10}
    \multirow{-2}{*}{every 8}   & gated (ours) & \textbf{0.08} & 0.02          & \textbf{0.08} & \textbf{0.059} & \textbf{1.01} & \textbf{1.62} \\
    \bottomrule
  \end{tabular}}
\end{table}

\subsection{How Often to Look}
\label{sec:supp_tradeoff}

GlanceDrive-static takes a Look every 4 timesteps, the shortest rhythm that the H100 allows in real time (\cref{sec:glance}).
Rarer Looks make the Glances run longer, and since a Glance costs about a third of a Look, they save time.
We test them with the same Glance model, in closed and open loop.

\paragraph{Closed loop.}
\Cref{tab:supp_rhythm_cl} drives GlanceDrive-static with a Look every 4, 5, 6 and 8 timesteps on the 100 AlpaSim scenes of \cref{sec:supp_gate}, offline and scored as in \cref{tab:alpasim_nodelay}, next to a Look at every timestep and to GlanceDrive-dynamic, whose drives of \cref{tab:alpasim_nodelay} on these scenes we reuse.
The latency is the time per simulation step on one H100, as in \cref{tab:alpasim_nodelay}, and the speed-up is over the 1{,}320\,ms of the original model; for a Look every $n\neq4$ timesteps, we combine the measured times of a step with a Look and of a step with a Glance in the timed drives of GlanceDrive-static, which give the measured 320\,ms for $n=4$.
Rarer Looks save little time, because every simulation step also renders the cameras and runs the controller and the physics: a Look every 8 timesteps needs only 9\% less time per step than every 4.
They cost some driving quality: the car drives 2.36\,km per at-fault incident with a Look every 4 timesteps, against 1.47 to 1.85 with rarer Looks, although the rates of collisions and off-road events differ by at most three of the 100 drives.
A Look at every timestep does not drive better than a Look every 4 timesteps but needs 1.5 times as long per step.
GlanceDrive-dynamic is as fast as a Look every 8 timesteps (294 against 291\,ms) and is at fault as rarely as a Look every 4.

\begin{table}[t]
  \centering
  \caption{\textbf{Look rhythm in AlpaSim}: Alpamayo~1.5 with a Look every $n$ timesteps ($n=4$ is GlanceDrive-static) or with the Gaze Policy (GlanceDrive-dynamic), 100 scenes, offline. Latency per simulation step on one H100; speed-up over the original model.}
  \label{tab:supp_rhythm_cl}
  \footnotesize
  \setlength{\tabcolsep}{2.6pt}
  \resizebox{\ifdim\width>\columnwidth\columnwidth\else\width\fi}{!}{%
  \begin{tabular}{lcccccccc}
    \toprule
    \multirow{2}{*}{Looks} & \multicolumn{2}{c}{Collision$\downarrow$} & Off- & Plan & \multicolumn{2}{c}{AlpaSim score (km)$\uparrow$} & Latency & Speed- \\
    \cmidrule(lr){2-3}\cmidrule(lr){6-7}
    & all & at fault & road$\downarrow$ & dev.$\downarrow$ & all & at fault & (ms)$\downarrow$ & up$\uparrow$ \\
    \midrule
    every 1 & 0.07 & 0.02 & 0.08 & 0.072 & 1.03 & 1.55 & 495 & 2.67$\times$ \\
    \rowcolor{cvprblue!10}
    every 4 & 0.07 & 0.01 & 0.06 & 0.065 & 1.27 & 2.36 & 320 & 4.12$\times$ \\
    every 5 & 0.08 & 0.02 & 0.07 & 0.061 & 1.11 & 1.85 & 308 & 4.28$\times$ \\
    every 6 & 0.09 & 0.02 & 0.09 & 0.060 & 0.90 & 1.47 & 300 & 4.39$\times$ \\
    every 8 & 0.08 & 0.02 & 0.08 & 0.059 & 1.01 & 1.62 & 291 & 4.54$\times$ \\
    \midrule
    \rowcolor{cvprblue!10}
    Gaze Policy & 0.07 & 0.01 & 0.07 & 0.053 & 1.18 & 2.07 & 294 & 4.49$\times$ \\
    \bottomrule
  \end{tabular}}
\end{table}

\paragraph{Open loop.}
\Cref{tab:supp_rhythm_ol} compares the rhythms with other settings $(B,\tau)$ of the Gaze Policy on 100 PhysicalAI-AV validation clips (11{,}900 timesteps), all with the same Glance model.
The change in minADE$_1$ against GlanceDrive-static is paired by timestep, with a 95\% bootstrap interval over clips, and all rows are timed in the same session on the RTX PRO 6000, so their latencies differ slightly from \cref{fig:devices}.
GlanceDrive-dynamic is chosen on the paired training windows (\cref{sec:supp_policy}), not on these clips.
On them, it is the fastest version that is not significantly less accurate than GlanceDrive-static.
A Look every 5 timesteps is about as fast and as accurate, while a Look every 6 timesteps and the settings that hold more often are faster but significantly less accurate.
At similar accuracy, the Gaze Policy is faster than a fixed rhythm: with $B=0.83$\,m and $\tau=0.40$, it loses 2.5\,cm at 84\,ms, and a Look every 6 timesteps loses 2.8\,cm at 97\,ms.

\paragraph{Which version to use.}
GlanceDrive-static matches or exceeds GlanceDrive-dynamic in accuracy in several settings: on PhysicalAI-AV (minADE$_1$ 1.452 against 1.458\,m), on nuReasoning (NPS 70.72 against 70.68), in real time in AlpaSim (1.68 against 1.55\,km per at-fault incident) and on Qwen-Drive-1.0 in closed loop, while GlanceDrive-dynamic needs 7 to 17\% less time per timestep or simulation step.
GlanceDrive-static is preferable when the compute per timestep must be predictable, since every Look cycle costs the same (166\,$\pm$\,4 against 137\,$\pm$\,27\,ms in \cref{tab:paiav}), when a GPU leaves no time to spare beyond a Look every $k_{\min}$ timesteps, or for a new model or domain without paired windows to train the Gaze Policy.
GlanceDrive-dynamic is preferable when the average compute matters more than its variation, for example on a GPU shared with other tasks or to save energy; its saving grows with the share of timesteps at which the scene allows a Hold.

\begin{table}[t]
  \centering
  \caption{\textbf{Look rhythm and Gaze Policy settings on PhysicalAI-AV}: a Look every $n$ timesteps ($n=4$ is GlanceDrive-static) or the Gaze Policy with budget $B$ (m) and hold threshold $\tau$ ($(0.90, 0.275)$ is GlanceDrive-dynamic). Change in minADE$_1$ against GlanceDrive-static with its 95\% interval; latency per timestep on the RTX PRO 6000.}
  \label{tab:supp_rhythm_ol}
  \footnotesize
  \setlength{\tabcolsep}{4pt}
  \resizebox{\ifdim\width>\columnwidth\columnwidth\else\width\fi}{!}{%
  \begin{tabular}{lccc}
    \toprule
    \multirow{2}{*}{Looks} & Looks / Glances & Change in minADE$_1$ & Latency \\
    & / Holds (\%) & (cm), 95\% interval & (ms)$\downarrow$ \\
    \midrule
    \rowcolor{cvprblue!10}
    every 4 & 24 / 76 / 0 & 0 & 108 \\
    every 5 & 19 / 81 / 0 & $+0.4$ \,[$-1.6$, $+2.4$] & 101 \\
    every 6 & 16 / 84 / 0 & $+2.8$ \,[$+0.4$, $+5.6$] & 97 \\
    \midrule
    \multicolumn{4}{@{}l}{\emph{Gaze Policy}, $(B,\tau)$} \\
    $(0.59, 0.125)$ & 24 / 68 / 8 & $-0.2$ \,[$-1.0$, $+0.6$] & 111 \\
    \rowcolor{cvprblue!10}
    $(0.90, 0.275)$ & 23 / 43 / 34 & $+1.1$ \,[$-0.5$, $+2.7$] & 98 \\
    $(1.69, 0.325)$ & 18 / 35 / 47 & $+3.3$ \,[$+1.2$, $+5.3$] & 86 \\
    $(0.83, 0.400)$ & 23 / 19 / 58 & $+2.5$ \,[$+0.5$, $+4.6$] & 84 \\
    $(2.02, 0.375)$ & 16 / 28 / 56 & $+4.8$ \,[$+2.5$, $+7.1$] & 75 \\
    \bottomrule
  \end{tabular}}
\end{table}

\subsection{Deciding Without the Justification}
\label{sec:supp_justif}

One-Pass Decide plans from the decision phrase alone, without the justification that the model would write after it, such as ``since the lane is clear ahead''.
To test whether the justification helps the plan, we change only the reasoning.
The released Alpamayo~1.5 writes its reasoning as released, and we plan twice from each reasoning, from the same noise: once after the full reasoning, and once after the same reasoning cut after its decision, so that ``Keep lane since the lane is clear ahead'' becomes ``Keep lane.''
The cut follows the decision set of One-Pass Decide (\cref{sec:supp_opd}): the reasoning keeps the longest phrase of the set that starts it, or its first clause if no phrase does.
We use the 100 clips of the first draw of \cref{tab:paiav}, every fourth of their 120 timesteps (3{,}000 timesteps, 18{,}000 sampled reasonings), and the planner of the row ``+ Noise-free planner'' of \cref{tab:ablation}, the last one that still writes its reasoning.
At each timestep, the model writes six sampled reasonings, which give minADE$_6$ over the whole trajectory and over its first 3\,s, and the first one, planned from zero noise, gives minADE$_1$.
Almost every reasoning has a justification (99.6\%), and 98.3\% of them start with a phrase of the decision set.

\Cref{tab:supp_justif} shows that the plan does not need the justification: without it, minADE$_1$ and minADE$_6$ are 3.8 and 1.9\,cm lower, both significant in a bootstrap over clips, and minADE$_6$ over the first 3\,s is the same within 0.3\,cm.
The decision alone thus gives the action expert what it needs, and writing the justification only costs time: the model writes 15.5 tokens per reasoning, against 6.8 for the decision with its closing tokens.

The third row of \cref{tab:supp_justif} decides with One-Pass Decide, the row ``+ One-Pass Decide'' of \cref{tab:ablation} on the same timesteps: it scores the decision set instead of writing and plans its top decision with the same planner, and its minADE$_6$ comes from six random starts of that plan, as in \cref{tab:ablation}.
It is as accurate as writing the decision alone and faster: per timestep, writing only the decision still takes 369\,ms, against 514\,ms for the full reasoning and 326\,ms for One-Pass Decide.
The three rows are timed as in \cref{tab:ablation} but together in one session, so their latencies differ slightly from \cref{tab:ablation}; writing only the decision stops greedy decoding after the decision, at 5.3 tokens with its closing tokens on average.

\begin{table}[t]
  \centering
  \caption{\textbf{Planning with and without the justification} on PhysicalAI-AV, released Alpamayo~1.5: the written reasoning in full or cut after its decision, and One-Pass Decide, which writes none. minADE$_6$ over the first 3\,s and latency per timestep on one H100 in the last two columns.}
  \label{tab:supp_justif}
  \small
  \setlength{\tabcolsep}{4pt}
  \resizebox{\ifdim\width>\columnwidth\columnwidth\else\width\fi}{!}{%
  \begin{tabular}{@{}lcccc@{}}
    \toprule
    \multirow{2}{*}{Reasoning} & minADE$_1$ & minADE$_6$ & minADE$_6$, & Latency \\
    & (m)$\downarrow$ & (m)$\downarrow$ & 3\,s (m)$\downarrow$ & (ms)$\downarrow$ \\
    \midrule
    Full reasoning  & 1.667             & 0.970             & 0.203          & 514             \\
    Decision only   & \underline{1.629} & \textbf{0.952}    & \textbf{0.200} & \underline{369} \\
    One-Pass Decide & \textbf{1.618}    & \underline{0.953} & \textbf{0.200} & \textbf{326}    \\
    \bottomrule
  \end{tabular}}
\end{table}

\begin{table}[t]
  \centering
  \caption{\textbf{Driving with and without the justification} in AlpaSim: Alpamayo~1.5 on 100 scenes, offline, with a full read at every timestep, scored as in \cref{tab:alpasim_nodelay}.}
  \label{tab:supp_justif_cl}
  \small
  \setlength{\tabcolsep}{4pt}
  \resizebox{\ifdim\width>\columnwidth\columnwidth\else\width\fi}{!}{%
  \begin{tabular}{lcccccc}
    \toprule
    \multirow{2}{*}{Reasoning} & \multicolumn{2}{c}{Collision$\downarrow$} & Off- & Plan & \multicolumn{2}{c}{AlpaSim score (km)$\uparrow$} \\
    \cmidrule(lr){2-3}\cmidrule(lr){6-7}
    & all & at fault & road$\downarrow$ & dev.$\downarrow$ & all & at fault \\
    \midrule
    Full reasoning (written)  & 0.10 & 0.02 & 0.05 & 0.26 & 1.04 & 2.24 \\
    Decision only (written)   & 0.08 & 0.02 & 0.08 & 0.29 & 0.96 & 1.53 \\
    One-Pass Decide           & 0.07 & 0.02 & 0.08 & 0.07 & 1.03 & 1.55 \\
    \bottomrule
  \end{tabular}}
\end{table}

In closed loop, we drive 100 of the 913 AlpaSim scenes offline with a full read at every timestep, with three versions of Alpamayo~1.5 (\cref{tab:supp_justif_cl}).
The first is the released model, which writes its full reasoning (the drives of \cref{tab:alpasim_nodelay} on these scenes).
The second writes only its decision, cut by the same rule, and then plans as released.
The third is One-Pass Decide, with our engine and noise-free planner as in \cref{tab:ablation}.
Writing only the decision drives as well as writing the full reasoning: the rates of collisions and off-road events differ by at most three of the 100 drives, and at-fault collisions are equal.
The AlpaSim scores rest on only 7 to 10 incidents per version.
One-Pass Decide drives as well and keeps its plan far more stable from one timestep to the next (plan deviation 0.07 against 0.26).
In open and closed loop, the decision is thus enough: the justification costs latency but does not improve the driving.

\subsection{Amount of Training Data}
\label{sec:supp_data_amount}

The Glance model on PhysicalAI-AV learns from 4{,}000 windows of 2{,}000 training clips (\cref{sec:supp_data}).
To test whether more data helps, we train it again with the same recipe on 3{,}968 and 5{,}904 clips (7{,}936 and 11{,}808 windows).
Both sets keep the 2{,}000 clips and add clips from other training chunks, two windows per clip, and training still runs for one epoch, so it takes two and three times as many steps.
We compare the three models as GlanceDrive-static, in open loop on the three draws of \cref{tab:paiav} and in closed loop on 100 AlpaSim scenes, offline (\cref{tab:supp_data_amount}).
In closed loop, the three models are driven together in drives of their own, so the row of 2{,}000 clips differs slightly from the drives with a Look every 4 timesteps in \cref{tab:supp_rhythm_cl}.

More data does not help.
In open loop, minADE$_1$ changes by at most 1.2\,cm, while minADE$_6$ rises by 2.7 and 7.8\,cm, in every draw.
In closed loop, the three models differ by at most two of the 100 drives in collisions, at-fault collisions and off-road events, and their plans stay as stable.
2{,}000 clips are thus enough for the Glance model, which learns to update the KV cache of a Look rather than to drive.

\begin{table}[t]
  \centering
  \caption{\textbf{Amount of training data for the Glance model}: GlanceDrive-static on the released Alpamayo~1.5, in open loop on PhysicalAI-AV (mean and standard deviation over the three draws, as \cref{tab:paiav}) and in closed loop on 100 AlpaSim scenes (offline, scored as \cref{tab:alpasim_nodelay}).}
  \label{tab:supp_data_amount}
  \footnotesize
  \setlength{\tabcolsep}{2.6pt}
  \resizebox{\ifdim\width>\columnwidth\columnwidth\else\width\fi}{!}{%
  \begin{tabular}{lcccccccc}
    \toprule
    \multirow{3}{*}{Clips} & \multicolumn{2}{c}{Open loop} & \multicolumn{6}{c}{Closed loop} \\
    \cmidrule(lr){2-3}\cmidrule(l){4-9}
    & minADE$_1$ & minADE$_6$ & \multicolumn{2}{c}{Collision$\downarrow$} & Off- & Plan & \multicolumn{2}{c}{AlpaSim score (km)$\uparrow$} \\
    \cmidrule(lr){4-5}\cmidrule(l){8-9}
    & (m)$\downarrow$ & (m)$\downarrow$ & all & at fault & road$\downarrow$ & dev.$\downarrow$ & all & at fault \\
    \midrule
    \rowcolor{cvprblue!10}
    2{,}000 & 1.452\pmsd{0.214} & 0.836\pmsd{0.115} & 0.07 & 0.01 & 0.07 & 0.065 & 1.18 & 2.06 \\
    3{,}968 & 1.464\pmsd{0.211} & 0.863\pmsd{0.112} & 0.09 & 0.02 & 0.05 & 0.067 & 1.17 & 2.35 \\
    5{,}904 & 1.446\pmsd{0.216} & 0.914\pmsd{0.111} & 0.09 & 0.02 & 0.06 & 0.071 & 1.08 & 2.03 \\
    \bottomrule
  \end{tabular}}
\end{table}

\end{document}